\documentclass[10pt,twocolumn,letterpaper]{article}
\def\projectroot{main/}
\usepackage[pagenumbers]{main/cvpr}

\usepackage[T1]{fontenc}
\usepackage{multirow,tabularx,array,listings}
\usepackage[protrusion=false]{microtype}

\newcommand{\Emean}{E_{\phi}^{\mathrm{mean}}}

\lstdefinestyle{prompt}{basicstyle=\ttfamily\footnotesize,breaklines=true,
 breakatwhitespace=false,columns=fullflexible,keepspaces=true,
 showstringspaces=false,frame=single,rulecolor=\color{black!25},
 aboveskip=6pt,belowskip=6pt}
\makeatletter
\renewcommand{\paragraph}{\@startsection{paragraph}{4}{\z@}
  {-6pt plus -2pt minus -2pt}{-1em}{\normalfont\normalsize\bfseries}}
\let\cvprrunin\paragraph
\makeatother

\usepackage{stfloats}
\definecolor{MyForestGreen}{rgb}{0.13, 0.55, 0.13} 

\definecolor{cvprblue}{rgb}{0.21,0.49,0.74}
\usepackage[pagebackref,breaklinks,colorlinks,allcolors=cvprblue,hypertexnames=false]{hyperref}

\newcommand{\suppfig}[2]{%
  \renewcommand{\thefigure}{#1.\arabic{figure}}%
  \renewcommand{\theHfigure}{supp.#1.\arabic{figure}}%
  \setcounter{figure}{\numexpr#2-1\relax}%
}
\newcommand{\supptab}[2]{%
  \renewcommand{\thetable}{#1.\arabic{table}}%
  \renewcommand{\theHtable}{supp.#1.\arabic{table}}%
  \setcounter{table}{\numexpr#2-1\relax}%
}
\def\confName{CVPR}
\def\confYear{2027}
\title{CamoPoint: Learning Mask-Aware Corrective Point Prompting for Camouflaged Object Detection}
\author{%
\parbox{0.95\textwidth}{\centering
Yanfeng Liu\textsuperscript{1,2,*}, Qiwei Ma\textsuperscript{3,2,*}, Quanlin Chen\textsuperscript{5,6},
Xichuan Zhang\textsuperscript{2}, Ke Yang\textsuperscript{2,1,\textdagger}, Puhong Duan\textsuperscript{3}, Xudong Kang\textsuperscript{3,4}\endgraf
\vspace{4pt}
\textsuperscript{1}National University of Defense Technology\quad
\textsuperscript{2}Intelligent Game and Decision Lab\quad
\textsuperscript{3}Hunan University\\
\textsuperscript{4}Yuelushan Center for Industrial Innovation\quad
\textsuperscript{5}Sun Yat-sen University\quad
\textsuperscript{6}Shenzhen Loop Area Institute\endgraf
\vspace{3pt}
{\tt\small \{liuyanfeng1202, yangke13\}@nudt.edu.cn}\endgraf
}%
}
\makeatletter
\def\@maketitle{%
  \newpage\null
  \vskip 0pt
  \begin{center}
    {\Large\bfseries \@title\par}
    \vspace{8pt}
    {\normalsize\lineskip .5em
      \begin{tabular}[t]{c}\@author\end{tabular}\par}
    \vspace{1.72pt}
  \end{center}
}
\makeatother
\begin{document}
\maketitle
\begingroup
\renewcommand{\thefootnote}{}
\footnotetext{%
\begin{tabular}[t]{@{}l@{\hspace{0.4em}}l@{}}
\textsuperscript{*}Equal contribution.\\
\textsuperscript{\textdagger}Corresponding author.
\end{tabular}%
}
\endgroup
\raggedbottom
\begin{abstract}
Camouflaged object detection (COD) requires segmenting objects that closely resemble their surroundings. Although point prompts can localize a camouflaged object, the resulting mask may still omit foreground regions or include nearby background. This motivates learning corrective point prompts conditioned on the current mask. We propose \textbf{CamoPoint}, a framework that trains a multimodal large language model (MLLM) to generate initial and mask-aware corrective point prompts for a frozen SAM2 segmenter. In inference, initial points guide SAM2 to produce a mask. The MLLM then inspects the image and mask, choosing to stop or generate corrective points for refinement by SAM2. For training, we construct CamoPoint5K by filtering teacher-generated point prompts according to the segmentation quality of their induced masks. Supervised fine-tuning  (SFT) initializes discovery, followed by two reinforcement learning (RL) stages: (1) the first stage optimizes the discovery policy to generate more effective initial prompts; (2) the second stage optimizes the mask-aware inspection policy that observes the original image and the current mask to generate corrective prompts. The inspection objective combines signed IoU improvement with rewards for placing positive points in missed foreground and negative points in falsely included background. Experiments on three COD benchmarks show that CamoPoint outperforms the evaluated MLLM--SAM baselines and most of the compared dedicated COD networks, while ECSSD and VIAC evaluations demonstrate transfer to salient object detection and visible--infrared COD without additional training.
\end{abstract}

\section{Introduction}
Camouflaged object detection (COD) aims to segment objects that blend closely into their surroundings~\cite{le2019camo,fan2020cod}. Unlike salient objects, camouflaged objects exhibit colors, textures, and boundaries that closely resemble the background. Consequently, camouflaged object detection requires distinguishing subtle foreground regions from visually similar backgrounds while preserving their complete object extent.
\begin{figure}[t]
\centering
\includegraphics[width=\columnwidth]
{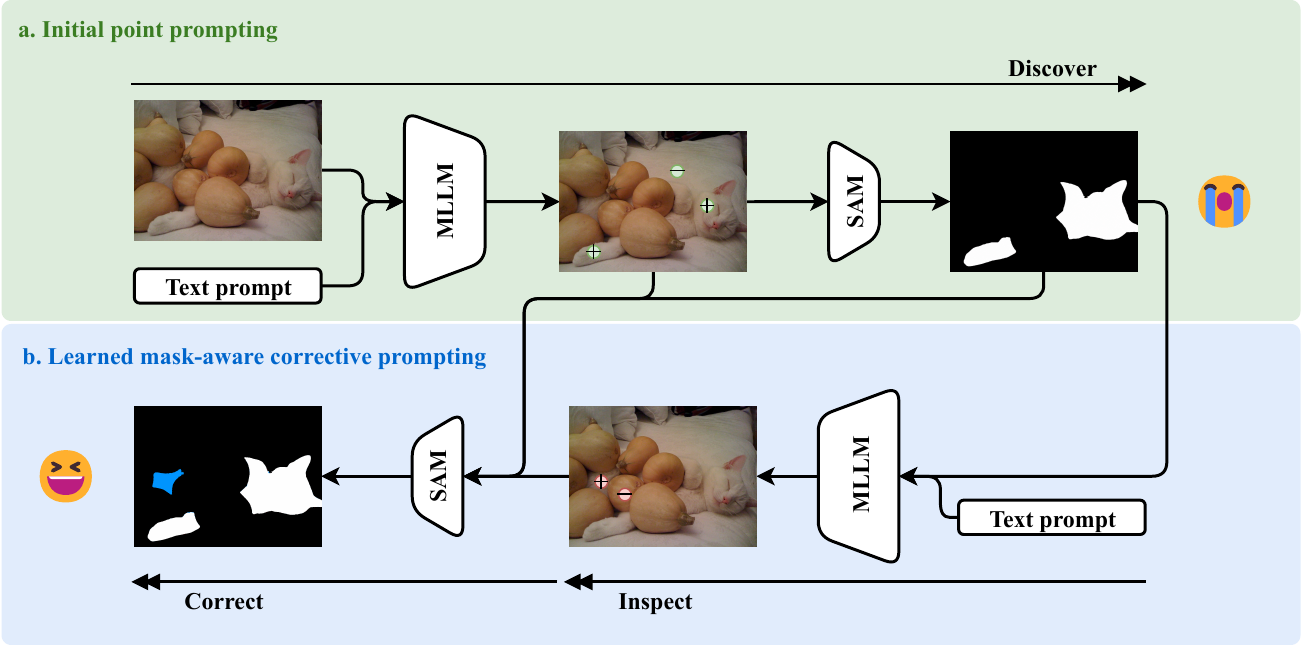}
\caption{Motivation for mask-aware corrective point prompting. 
(a) Initial point prompts can localize a camouflaged object while leaving part of the foreground unsegmented.
(b) CamoPoint inspects the image and current mask and supplies corrective points to guide SAM2 refinement.
Blue highlights recovered foreground.}
\label{fig:motivation}
\end{figure}

Existing COD methods mainly rely on dedicated networks to predict segmentation masks directly from images. These methods improve object localization and boundary delineation through enhanced feature representations, multi-scale modeling, and boundary-aware learning~\cite{fan2020cod,mei2021pfnet,pang2022zoomnet,sun2022bgnet}. SegMaR~\cite{jia2022segmar} and HitNet~\cite{hu2023hitnet} further refine predictions through progressive refinement and iterative feature feedback. Recent MLLM-based methods adopt a prompt-driven segmentation paradigm. An MLLM generates prompts from the input image, and a segmentation model such as SAM or SAM2~\cite{kirillov2023sam,ravi2024sam2} uses them to produce masks. Seg-R1, Seg-Zero, and SAM-R1~\cite{you2025segr1,liu2025segzero,huang2025samr1} introduce reinforcement learning (RL) to optimize prompt generation. Other studies have explored mask-conditioned refinement through RL and iterative point correction~\cite{du2026samveteran,jiang2026ibisagent,tan2025arguscogito}. 

As illustrated in \Cref{fig:motivation}, initial point prompts may localize a camouflaged object without recovering its complete extent. The resulting mask may omit subtle foreground regions and include visually similar background. Although recent studies have explored mask-conditioned refinement, learning to coordinate initial point discovery with subsequent correction remains an important challenge for COD. This raises a key question: \textbf{\textit{how can an MLLM learn both capabilities while optimizing corrective-point placement and segmentation improvement?}} To address this problem, we propose \textbf{CamoPoint}, a framework for learning mask-aware corrective point prompting for COD with a frozen SAM2. The inference process has two stages: discovery and inspection. In discovery, the MLLM generates positive and negative points from the original image, and SAM2 produces an initial mask. During inspection, the MLLM examines the original image together with the current mask overlay and chooses whether to stop or generate corrective points. If correction is selected, SAM2 refines the mask using the initial points, the current mask, and the new points. Unless otherwise stated, we use one inspection step after discovery.
For training, we automatically construct CamoPoint5K by filtering teacher-generated responses according to the segmentation quality induced by the point prompts. Supervised fine-tuning (SFT) on this dataset initializes discovery, followed by two RL stages: (1) RL-Discovery improves initial prompts using mask-quality and point-placement rewards. (2) RL-Inspection trains the model to generate corrective prompts conditioned on the current mask. Its reward combines signed IoU improvement with rewards for positive points in missed foreground and negative points in falsely included background, providing feedback on both segmentation changes and corrective point locations. Our contributions are summarized as follows:
\begin{itemize}
    \item We propose CamoPoint, a framework for learning mask-aware corrective point prompting for COD with a frozen SAM2. It learns initial discovery prompts and mask-conditioned corrective prompts, with inspection training guided by segmentation improvement and error-region point placement.
    \item We automatically construct CamoPoint5K, a quality-filtered dataset of teacher-generated reasoning traces and positive and negative point prompts, selecting examples according to the segmentation quality.
    \item Experiments on three COD benchmarks show that CamoPoint outperforms the evaluated MLLM--SAM baselines and most of the compared dedicated COD networks. Further analyses examine inspection gains on difficult and multi-object images, while ECSSD and VIAC evaluations demonstrate transfer to salient object detection (SOD) and visible--infrared COD without additional training.
    
\end{itemize}
\section{Related Work}

\subsection{Camouflaged Object Detection}
Camouflaged object detection aims to segment objects that blend into their surroundings. SINet~\cite{fan2020cod} and PFNet~\cite{mei2021pfnet} adopt search--identification and positioning--focusing strategies, respectively, while ZoomNet~\cite{pang2022zoomnet} and BGNet~\cite{sun2022bgnet} exploit mixed-scale features and boundary semantics. Progressive refinement is explored through segment--magnify--reiterate processing in SegMaR~\cite{jia2022segmar} and high-resolution iterative feedback in HitNet~\cite{hu2023hitnet}. 
These methods refine predictions through region resampling or internal feature feedback. Our method instead trains an MLLM to inspect the predicted mask and generate corrective prompts for SAM2.

\subsection{SAM-Based Camouflaged Object Detection}  
SAM~\cite{kirillov2023sam} and SAM2~\cite{ravi2024sam2} enable promptable segmentation, but camouflage remains challenging~\cite{tang2023samcod}. SAM-Adapter~\cite{chen2023samadapter} introduces task-specific adapters, SAM-COD~\cite{chen2024samcod} combines prompt adaptation with knowledge distillation, and Chen et al.~\cite{chen2025adaptive} study automatic prompting and adaptive refinement. For automated prompting, GenSAM~\cite{hu2024gensam} derives spatial prompts from task descriptions, ProMaC~\cite{hu2024promac} iterates a prompt--mask cycle, and ArgusCogito~\cite{tan2025arguscogito} integrates semantic and geometric cues for iterative point refinement. DSS~\cite{yang2026dss} instead selects among generated mask candidates.
CamoPoint focuses on training the prompt generator to locate errors in the current mask while keeping SAM2 frozen.

\setcounter{dbltopnumber}{1}
\setcounter{topnumber}{1}
\newlength{\CamoLayoutColumnWidth}
\setlength{\CamoLayoutColumnWidth}{\columnwidth}
\begin{figure*}[t]
    \centering
    \includegraphics[width=\textwidth]{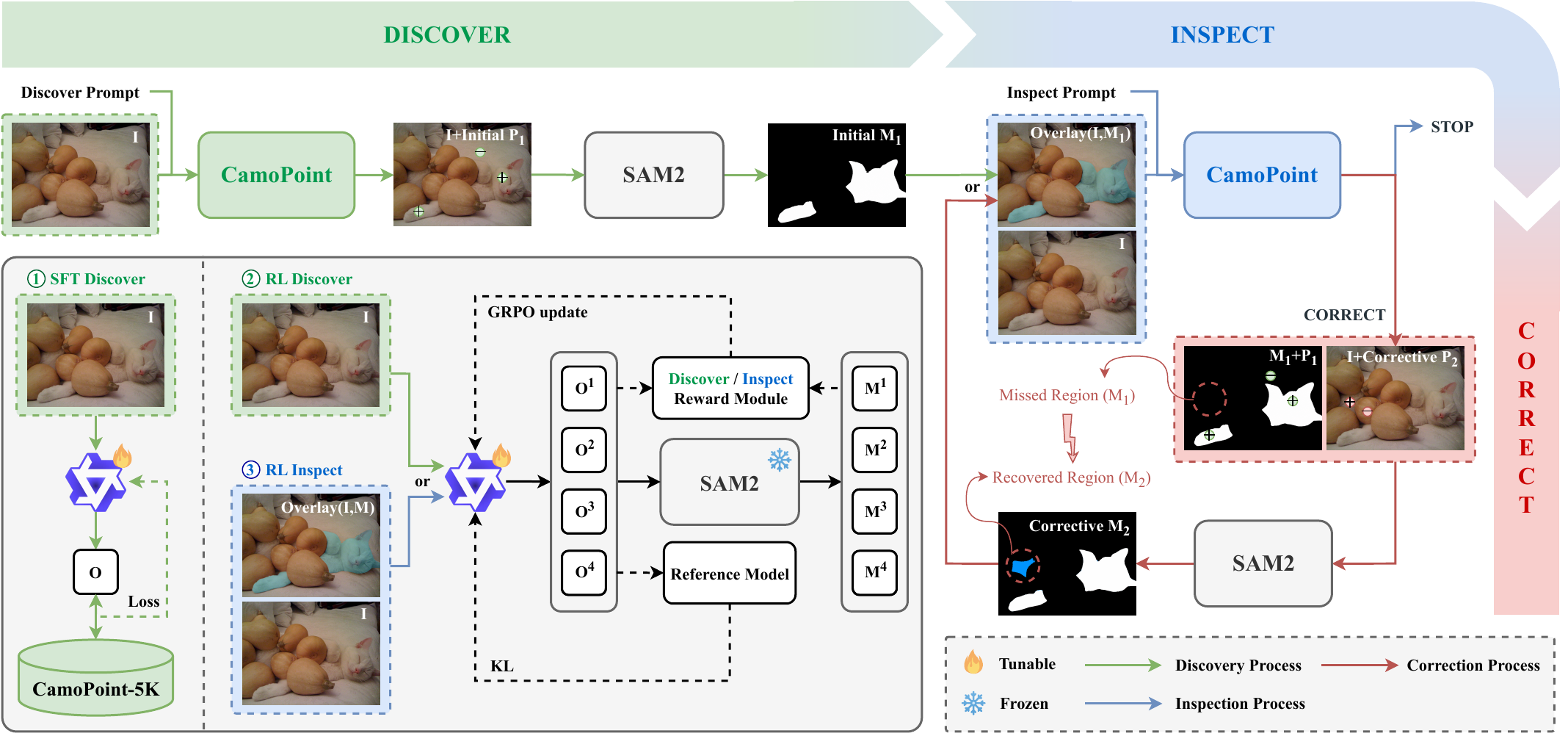}
    \caption{Overview of CamoPoint. Top and right: the prompt generator first produces initial points for a frozen SAM2, then observes the image and current mask to select STOP or generate corrective points. Bottom left: the training procedure, consisting of cold-start supervised fine-tuning on CamoPoint5K followed by discovery and inspection reinforcement learning.}  
    \label{fig:camopoint-framework}\label{fig:framework}
\end{figure*}

\subsection{Multimodal Learning and Segmentation Agents}
Multimodal adaptation spans shared representations across modalities and tasks in G-Substrate~\cite{li2026graph}, vision--language modeling for synthetic aperture radar imagery in SARVLM~\cite{ma2025sarvlm}, and comparisons of domain-specific and general-purpose MLLMs for remote sensing~\cite{ma2026remoteunderstanding}. For segmentation, Seg-R1~\cite{you2025segr1} and SAM-R1~\cite{huang2025samr1} optimize prompts using mask-quality rewards, while Seg-Zero~\cite{liu2025segzero} rewards spatial prompt accuracy. Interactive refinement methods include SegAgent~\cite{zhu2025segagent}, trained on simulated annotator trajectories; RSAgent~\cite{he2025rsagent}, combining visual feedback with multi-turn tool use; and IBISAgent~\cite{jiang2026ibisagent}, using error-region click rewards and segmentation improvement. SAM-Veteran~\cite{du2026samveteran} learns mask-conditioned refinement and adaptive termination, while DIAL~\cite{li2026same} studies when additional computation benefits LLM agents.

However, learning mask-aware corrective point prompts specifically
for COD remains underexplored. CamoPoint addresses this problem. Quality-filtered SFT and discovery RL establish the initial prompts, while inspection RL combines signed IoU improvement with rewards for positive points in missed foreground and negative points in falsely included background.
\section{Methodology}
\label{sec:method}

\subsection{Framework Overview}

Given an image $I$ containing camouflaged objects, our goal is to generate a binary mask $M$ that closely matches the manually annotated ground-truth mask $G$. As shown in \Cref{fig:camopoint-framework}, CamoPoint consists of the discovery stage and inspection stage with correction.

The first stage performs initial discovery. The model $\pi_{\mathrm{Discover}}$ observes the original image $I$ and generates an initial set of positive and negative point prompts $P_1$. SAM2 then produces the initial mask $M_1$:
\begin{equation}
\begin{aligned}
P_1&=\pi_{\mathrm{Discover}}(I),\\
M_1&=\mathrm{SAM2}(I,P_1).
\end{aligned}
\label{eq:initial-discovery}
\end{equation}
The second stage performs mask-aware inspection. The policy $\pi_{\mathrm{Inspect}}$ observes the original image and the current mask overlay $\operatorname{Overlay}(I,M_1)$ and selects an action $a\in\{\texttt{STOP},\texttt{CORRECT}\}$. STOP preserves the initial mask, whereas CORRECT generates corrective points $P_2$ and obtains $M_2$. For simplicity, when used as a mask prompt to SAM2, $M_1$ denotes the low-resolution logits associated with the initial mask:
\begin{equation}
\begin{gathered}
(a,P_2)=\pi_{\mathrm{Inspect}}
\!\left(I,\operatorname{Overlay}(I,M_1)\right),\\[2pt]
M_2=
\left\{
\begin{array}{@{}l@{\enspace}l@{}}
M_1, & a=\texttt{STOP},\\
\mathrm{SAM2}(I,M_1,P_1\cup P_2),
& a=\texttt{CORRECT}.
\end{array}
\right.
\end{gathered}
\label{eq:mask-correction}
\end{equation}

\subsection{Automatic Construction of CamoPoint5K}
To equip the model with basic object localization, point-prompt generation, and structured output capabilities, we construct a point-prompt dataset automatically filtered by segmentation quality.
The pipeline consists of four steps: deduplication, prompt generation, SAM2-based mask evaluation, and quality filtering.

\paragraph{Data sources and deduplication.}
We assemble candidate images and segmentation annotations from CAMO~\cite{le2019camo}, COD10K~\cite{fan2020cod}, ACOD2K~\cite{song2023fdnet}, ACOD-12K~\cite{wang2024acod12k}, and PlantCamo~\cite{yang2025plantcamo}.
We remove exact duplicates within the candidate pool and matches to benchmark test images using hashes of decoded RGB pixels and image dimensions. The construction pipeline, deduplication procedure, and training--validation splits are detailed in the supplementary material \textcolor{red}{Sec.~A}.

\paragraph{Prompt generation.}
For each candidate image, we use Qwen3.7-Max to generate a structured object analysis and a parseable set of positive and negative point prompts, enclosed in \texttt{<think>...</think>} and
\texttt{<answer>...</answer>} tags, respectively.

\paragraph{SAM2-based evaluation and quality filtering.}
For each image $I_i$ with a usable teacher response,
we convert the generated point coordinates and
foreground/background labels into SAM2-compatible
point prompts $P_i$.
We evaluate the resulting mask against the ground-truth
mask $G_i$ using IoU:
\begin{equation}
q_i=\operatorname{IoU}\!\left(
\operatorname{SAM2}(I_i,P_i),G_i
\right).
\label{eq:data-quality}
\end{equation}
After excluding unsuccessful prompt-generation, 10,437 valid examples remain. We retain 5,092 examples with $q_i \geq 0.7$ to form CamoPoint5K.

\subsection{Two-Stage Reinforcement Learning}

Starting from the model \textbf{SFT-Discovery} obtained by supervised fine-tuning on CamoPoint5K, we sequentially optimize the discovery and inspection policies using group relative policy optimization (GRPO)~\cite{shao2024deepseekmath}. To expose the policies to varying levels of camouflage difficulty, reinforcement learning draws on the broader pool of 10,437 deduplicated images.

As shown in \Cref{fig:camopoint-framework}, both stages follow a shared optimization procedure. Given a visual input, the policy samples a group of $B$ candidate outputs. These outputs and their corresponding SAM2 predictions are evaluated by the stage-specific reward module. GRPO uses the relative rewards within each group to update the policy, while a Kullback--Leibler (KL) penalty constrains its deviation from a frozen reference model initialized from the starting checkpoint of that stage.

\paragraph{Stage I: Discovery Policy Optimization.}
We initialize the discovery policy from the SFT-Discovery model. Given only the original image $I_i$, the policy samples candidate outputs $\{O_i^b\}_{b=1}^{B}$, from which positive and negative point prompts $\{P_i^b\}_{b=1}^{B}$ are extracted. SAM2 converts these prompts into candidate masks $\{M_i^b\}_{b=1}^{B}$. 
The discovery reward module evaluates the generated outputs, point placement, and segmentation quality to guide policy optimization. This stage produces the model \textbf{CamoPoint-Discovery}.

\paragraph{Stage II: Inspection Policy Optimization.}
We initialize the inspection policy from CamoPoint-Discovery. Before training, this model generates initial point prompts $P_i$ and masks $M_i$ for the training images. 
Conditioned on the original image $I_i$ and the mask overlay $\operatorname{Overlay}(I_i,M_i)$, the inspection policy samples
a group of candidate outputs $\{O_i^b\}_{b=1}^{B}$, each specifying a STOP or CORRECT action and, when applicable, incremental corrective points. A CORRECT action invokes SAM2 to obtain a refined mask $\{M_i^b\}_{b=1}^{B}$, whereas STOP retains the initial mask $M_i$.
The inspection reward module evaluates the corrective points and the refined masks, and the same GRPO
procedure optimizes the policy to obtain the model \textbf{CamoPoint-Inspection}.

\subsection{Reward Design for Discovery and Inspection}

\cvprrunin*{Stage I: Initial discovery reward.}

During discovery, the output must contain complete \texttt{<think>} and \texttt{<answer>} tags and a parseable list of points. The total reward is
\begin{equation}
R_{\mathrm{dis}}=R_{format}^{dis}+R_{mask}^{dis}+0.2R_{\mathrm{point}}^{\mathrm{dis}}.
\label{eq:dis-total-reward}
\end{equation}
The format reward $R_{format}^{dis}$ is $1$ for valid outputs and $0$ otherwise.

\paragraph{Mask-level reward.} To assess both region overlap and structural consistency, we adopt the mask-level reward from ~\cite{you2025segr1}:
\begin{equation}
R_{mask}^{dis}=0.7\,\mathrm{IoU}(M_1,G)+0.3\,S_\alpha(M_1,G).
\label{eq:dis-mask-reward}
\end{equation}
\paragraph{Point-level reward.} To directly constrain point locations and provide correct prompts to the segmenter, we define the point-level reward as
\begin{equation}
R_{\mathrm{point}}^{\mathrm{dis}}
=\frac{1}{4}\left(
r_+ + r_- + r_{\mathrm{band}} + r_{\mathrm{cov}}
\right).
\label{eq:dis-point-reward}
\end{equation}
\begin{equation}
r_+
=\frac{1}{|P_1^+|}\sum_{p\in P_1^+}\mathbf{1}[p\in G],
r_-
=\frac{1}{|P_1^-|}\sum_{p\in P_1^-}\mathbf{1}[p\notin G].
\label{eq:dis-point-accuracy}
\end{equation}
Here, $P_1^+$ and $P_1^-$ are the positive and negative point sets, and $r_+$ and $r_-$ denote the foreground and background hit rates. The boundary term $r_{\mathrm{band}}$ encourages negative points near the foreground boundary. Let $\operatorname{Dilate}_{\rho}(G)$ denote dilation of the ground-truth foreground $G$ using a $3\times3$ square structuring element for $\rho$ iterations. We define the exterior band and its point reward as
\begin{equation}
\begin{gathered}
\mathcal{B}_{\rho}(G)=\operatorname{Dilate}_{\rho}(G)\setminus G,\\
r_{\mathrm{band}}=\frac{1}{|P_1^-|}\sum_{p\in P_1^-}\mathbf{1}[p\in\mathcal{B}_{\rho}(G)].
\end{gathered}
\label{eq:dis-point-band}
\end{equation}
The dilation radius $\rho$ is set to $2\%$ of the shorter image side, rounded to the nearest integer and clipped to the range $[3,25]$ pixels. 

Spatial dispersion $r_{\mathrm{cov}}$ is used to encourage positive points at distinct locations. Specifically, we divide the bounding box of the ground-truth foreground into a $3\times3$ grid. Let $K$ be the number of distinct grid cells occupied by positive points: 
\begin{equation}
r_{\mathrm{cov}}=\min\!\left(\frac{K}{\min(3,|P_1^+|)},\,1\right).
\label{eq:dis-point-coverage}
\end{equation}

\begin{table*}[t]
\centering
\caption{COD benchmark comparison. COD training indicates task-specific training on COD data. D denotes Discover and D+I adds one Inspect step. Higher $S_\alpha$, $F_\beta^w$, and $E_\phi$ and lower $\mathcal{M}$ are better. Within the MLLM--SAM group, \textbf{bold} marks the best values and \underline{underlining} marks the second- and third-best values. Training datasets of the compared methods are detailed
in the supplementary material Sec.~A.}
\label{tab:main}
\begingroup
\footnotesize
\setlength{\tabcolsep}{1.8pt}
\renewcommand{\arraystretch}{1.08}
\begin{tabularx}{\textwidth}{@{}lccc*{12}{>{\centering\arraybackslash}X}@{}}
\toprule
\multirow{2}{*}{\shortstack[l]{Method\\(Params.)}}
& \multirow{2}{*}{Year}
& \multirow{2}{*}{\shortstack{COD\\Training}}
& \multirow{2}{*}{Stage}
& \multicolumn{4}{c}{NC4K}
& \multicolumn{4}{c}{COD10K}
& \multicolumn{4}{c}{CAMO} \\
\cmidrule(lr){5-8}\cmidrule(lr){9-12}\cmidrule(lr){13-16}
& & &
& $S_\alpha\uparrow$ & $F_\beta^w\uparrow$ & $E_\phi\uparrow$ & $\mathcal{M}\downarrow$
& $S_\alpha\uparrow$ & $F_\beta^w\uparrow$ & $E_\phi\uparrow$ & $\mathcal{M}\downarrow$
& $S_\alpha\uparrow$ & $F_\beta^w\uparrow$ & $E_\phi\uparrow$ & $\mathcal{M}\downarrow$ \\
\midrule
\multicolumn{16}{@{}l}{\textbf{Dedicated COD networks}} \\
\addlinespace[2pt]

DGNet~\cite{ji2023dgnet}
& 2023 & Yes & --
& .857 & .784 & .911 & .042
& .822 & .693 & .896 & .033
& .839 & .769 & .901 & .057 \\

FDNet~\cite{song2023fdnet}
& 2023 & Yes & --
& .865 & .803 & .911 & .042
& .857 & .763 & .918 & .028
& .836 & .777 & .886 & .066 \\

FSANet~\cite{zhang2024fsanet}
& 2024 & Yes & --
& .846 & .773 & .899 & .047
& .822 & .699 & .890 & .034
& .821 & .752 & .883 & .068 \\

MDSAM~\cite{gao2024mdsam}
& 2024 & Yes & --
& .875 & -- & .921 & .037
& .862 & -- & .921 & .025
& .852 & -- & .903 & .053 \\

ZoomNeXt~\cite{pang2024zoomnext}
& 2024 & Yes & --
& .903 & .863 & .951 & .028
& .898 & .827 & .956 & .018
& .889 & .857 & .945 & .041 \\

SPANet~\cite{zhang2024spanet}
& 2024 & Yes & --
& .849 & .788 & .906 & .045
& .835 & .727 & .905 & .031
& .822 & .772 & .883 & .070 \\

EPFDNet~\cite{fang2025epfdnet}
& 2025 & Yes & --
& .844 & .780 & .906 & .044
& .815 & .700 & .894 & .033
& .817 & .757 & .886 & .068 \\

LiteCOD~\cite{khan2025litecod}
& 2025 & Yes & --
& .870 & .822 & -- & .036
& .852 & .765 & -- & .026
& .841 & .796 & -- & .056 \\

SENet~\cite{hao2025senet}
& 2025 & Yes & --
& .889 & .843 & .933 & .032
& .865 & .780 & .925 & .024
& .888 & .847 & .932 & .039 \\

IP-SAM~\cite{zhang2026ipsam}
& 2026 & Yes & --
& .911 & .873 & .943 & .026
& .906 & .838 & .947 & .017
& .912 & .878 & .946 & .032 \\

\midrule
\multicolumn{16}{@{}l}{\textbf{MLLM--SAM pipeline}} \\
\addlinespace[2pt]

\multirow[c]{2}{*}{%
 \shortstack[l]{%
  InternVL3.5-8B~\cite{internvl352025}\\
  {\scriptsize (8B)}%
  }%
}
& \multirow[c]{2}{*}{2025}
& \multirow[c]{2}{*}{No}
& D
& .783 & .718 & .845 & .089
& .736 & .628 & .805 & .105
& .708 & .639 & .760 & .138 \\
& & & D+I
& .789 & .723 & .848 & .086
& .736 & .621 & .797 & .106
& .724 & .652 & .784 & .127 \\
\addlinespace[2pt]

\multirow[c]{2}{*}{%
 \shortstack[l]{%
  Qwen3-VL-8B-Instruct~\cite{bai2025qwen3vl}\\
  {\scriptsize (8B)}%
  }%
}
& \multirow[c]{2}{*}{2025}
& \multirow[c]{2}{*}{No}
& D
& .854 & .827 & .906 & .050
& .853 & .807 & .911 & .039
& .786 & .748 & .831 & .087 \\
& & & D+I
& .856 & .823 & .909 & .049
& .856 & .804 & .916 & .036
& .793 & .760 & .847 & .089 \\
\addlinespace[2pt]

\multirow[c]{2}{*}{%
  \shortstack[l]{%
    MiMo-V2.6-Flash~\cite{xiaomi2026mimov26flash}\\
    {\scriptsize (309B)}%
  }%
}
& \multirow[c]{2}{*}{2026}
& \multirow[c]{2}{*}{No}
& D
& .842 & .797 & .893 & .057
& .822 & .742 & .876 & .055
& .791 & .756 & .842 & .089 \\
& & & D+I
& .852 & .810 & .900 & .054
& .829 & .752 & .880 & .054
& .808 & .776 & .857 & .084 \\
\addlinespace[2pt]

\multirow[c]{2}{*}{%
  \shortstack[l]{%
    GLM-5.3-Flash~\cite{zai2026glm53flash}\\
    {\scriptsize (320B)}%
  }%
}
& \multirow[c]{2}{*}{2026}
& \multirow[c]{2}{*}{No}
& D
& .885 & \underline{.869} & .935 & \underline{.034}
& .884 & \underline{.854} & \underline{.942} & \underline{.024}
& .831 & .808 & .881 & .064 \\
& & & D+I
& \underline{.889} & \underline{.869}
& \underline{.939} & \underline{.033}
& \underline{.886} & .848 & .941 & .025
& \underline{.848} & \underline{.828} & \underline{.901} & \underline{.057} \\
\addlinespace[2pt]

\multirow[c]{2}{*}{%
  \shortstack[l]{%
    DeepSeek-V4.1-Flash~\cite{deepseek2026v41flash}\\
    {\scriptsize (552B)}%
  }%
}
& \multirow[c]{2}{*}{2026}
& \multirow[c]{2}{*}{No}
& D
& .874 & .854 & .924 & .039
& .867 & .825 & .925 & .031
& .831 & .812 & .886 & .063 \\
& & & D+I
& .884 & .864 & .932 & .035
& .876 & .835 & .930 & .029
& \underline{.846} & \underline{.828} & \underline{.900} & \underline{.057} \\
\addlinespace[2pt]
Seg-R1-7B~\cite{you2025segr1}
& 2025 & Yes & --
& .872 & .832 & .916 & .047
& .873 & .820 & .926 & .031
& .826 & .788 & .881 & .073 \\

\midrule

\multirow[c]{2}{*}{%
  \shortstack[l]{%
    \textbf{CamoPoint}\\
    {\scriptsize (8B)}%
  }%
}
& \multirow[c]{2}{*}{--}
& \multirow[c]{2}{*}{Yes}
& D
& \underline{.888} & \underline{.872}
& \underline{.936} & \underline{.033}
& \underline{.888} & \underline{.858}
& \underline{.944} & \underline{.023}
& .841 & \underline{.823} & .892 & \underline{.060} \\
& & & D+I
& \textbf{.895} & \textbf{.877}
& \textbf{.942} & \textbf{.030}
& \textbf{.895} & \textbf{.863}
& \textbf{.950} & \textbf{.022}
& \textbf{.858} & \textbf{.842}
& \textbf{.913} & \textbf{.053} \\
\bottomrule
\end{tabularx}
\endgroup
\end{table*}

\cvprrunin*{Stage II: Mask-aware inspection reward.}
The inspection policy outputs $a\in\{\texttt{STOP},\texttt{CORRECT}\}$. A valid response contains a tagged explanation and a parseable action: STOP has an empty point list, while \texttt{CORRECT} supplies valid signed points. The total reward is
\begin{equation}
R_{\mathrm{ins}}=R_{format}^{ins}+R_{improve}^{ins}+\frac{1}{2}R_{point}^{ins}.
\label{eq:cor-total-reward}
\end{equation}
The format reward $R_{format}^{ins}$ is 1 for valid outputs and 0 otherwise. A valid \texttt{STOP} receives a total reward of 1; invalid outputs receive a total reward of 0.

\paragraph{Mask improvement reward.} For a valid correction, define
\begin{equation}
R_{improve}^{ins}=\mathrm{IoU}(M_2,G)-\mathrm{IoU}(M_1,G).
\label{eq:cor-gain-reward}
\end{equation}
This term measures the signed change in mask quality: positive for improvement and negative for degradation.

\paragraph{Error-region point reward.} Positive corrections target missed foreground $E^+=G\setminus M_1$; negative corrections target false foreground $E^-=M_1\setminus G$. For a nonempty correction set $P_2=P_2^+\cup P_2^-$, we define
\begin{equation}
R_{point}^{ins}=\frac{\sum_{p\in P_2^+}\mathbf{1}[p\in E^+]
+\sum_{p\in P_2^-}\mathbf{1}[p\in E^-]}{|P_2|}.
\label{eq:cor-point-reward}
\end{equation}
This reward measures the fraction of newly generated points that fall within the corresponding error regions. 
\begin{figure*}[t]
\centering
\includegraphics[width=0.98\textwidth]{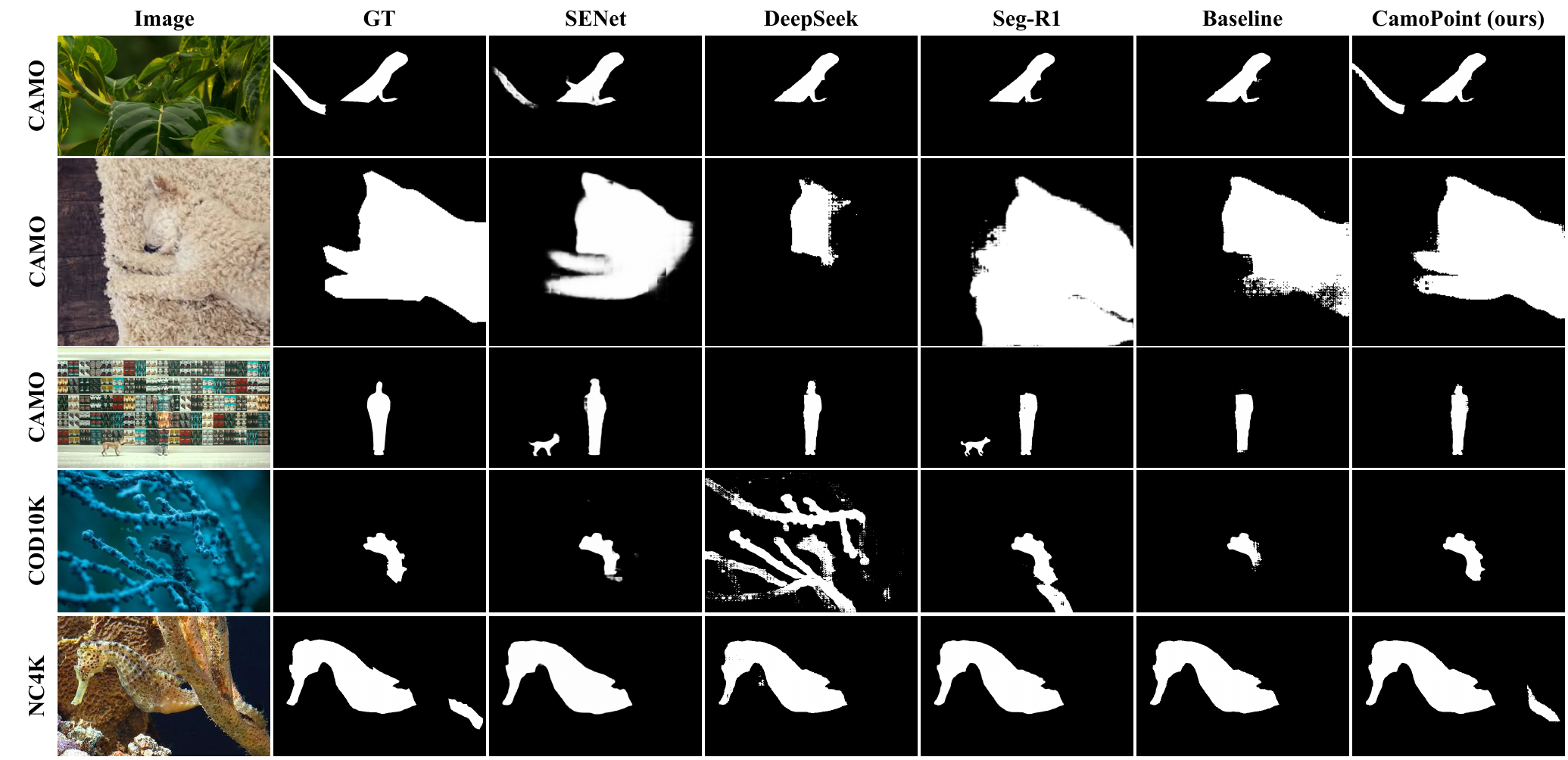}
\caption{Qualitative comparison with SENet, DeepSeek, Seg-R1, and the unadapted Qwen3-VL--SAM2 baseline. Examples are from CAMO (rows 1--3), COD10K (row 4), and NC4K (row 5). From left to right: input image, ground truth, and predictions from SENet, DeepSeek, Seg-R1, the baseline, and CamoPoint.}
\label{fig:qualitative}
\end{figure*}

\section{Experiments}
\label{sec:experiments}

\subsection{Experimental Setup}
\label{sec:setup}
\paragraph{Benchmarks and Metrics.}
We evaluate COD on CAMO-Test~\cite{le2019camo}, COD10K-Test~\cite{fan2020cod}, and NC4K~\cite{lv2021nc4k}. We further evaluate zero-shot transfer on ECSSD~\cite{yan2013ecssd} for SOD and VIAC~\cite{liu2026viac} for visible--infrared COD. We report structure measure $S_\alpha$~\cite{fan2017smeasure}, weighted F-measure $F_\beta^w$~\cite{margolin2014weightedf}, mean enhanced-alignment measure $\Emean$~\cite{fan2018emeasure}, and mean absolute error (MAE). For VIAC, we report adaptive E-measure $E_\phi^a$ instead of $\Emean$.

\paragraph{Implementation Details.}
We use Qwen3-VL-8B-Instruct~\cite{bai2025qwen3vl} as the prompt generator and SAM2.1 Hiera-Large as the mask generator. Throughout adaptation, we optimize the prompt generator using rank-16 low-rank adaptation (LoRA)~\cite{hu2021lora}, while keeping the mask generator frozen. SFT-Discovery and both RL stages are trained for three epochs. We use a learning rate of $10^{-4}$ for SFT-Discovery and $10^{-6}$ for each RL stage. For inspection, we construct the mask overlay by blending the predicted foreground with RGB $(0,220,255)$ at an opacity of 0.25. Complete prompts are provided in the supplementary material \textcolor{red}{Sec.~C}.

\paragraph{MLLM--SAM Pipeline.}
We evaluate Qwen3-VL-8B-Instruct~\cite{bai2025qwen3vl}, InternVL3.5-8B~\cite{internvl352025}, DeepSeek-V4.1-Flash~\cite{deepseek2026v41flash}, GLM-5.3-Flash~\cite{zai2026glm53flash}, and MiMo-V2.6-Flash~\cite{xiaomi2026mimov26flash} without COD-specific fine-tuning. As with CamoPoint, we report discovery-only results (D) and results after one inspection step (D+I). We use Qwen3-VL-8B-Instruct coupled with SAM2 in the discovery-only setting as our baseline.
\subsection{Experimental Results}
\label{sec:results}
\paragraph{Quantitative Analysis.}
\Cref{tab:main} shows that CamoPoint achieves the best final
results across all four metrics on all three benchmarks among
the evaluated MLLM--SAM methods, including the COD-trained
Seg-R1. It also outperforms most of the compared dedicated COD
networks. These results demonstrate the effectiveness of
task-specific prompt learning.

\begin{table}[!t]
\centering
\caption{Contributions of the learning stages on CAMO and NC4K.
Green values show changes from CamoPoint-Discovery to
CamoPoint-Inspection, multiplied by 100.}
\label{tab:stages}
\begingroup
\scriptsize
\setlength{\tabcolsep}{1pt}
\renewcommand{\arraystretch}{1.12}
\newcommand{\stagegain}[1]{{\fontsize{6}{7}\selectfont
  \textcolor{MyForestGreen}{(#1)}}}
\newcommand{\stageval}[2]{\mbox{\textbf{#1}\,\stagegain{#2}}}

\begin{tabularx}{\columnwidth}
  {@{}l*{4}{>{\centering\arraybackslash}X}@{}}
\toprule
Stage & $S_\alpha\uparrow$ & $F_\beta^w\uparrow$
      & $\Emean\uparrow$ & MAE$\downarrow$ \\
\midrule
\multicolumn{5}{c}{CAMO (250)}\\
\midrule
Baseline             & .7862 & .7484 & .8314 & .0867\\
SFT-Discovery        & .8289 & .8083 & .8833 & .0679\\
CamoPoint-Discovery  & .8412 & .8227 & .8919 & .0604\\
CamoPoint-Inspection
  & \stageval{.8576}{+1.64}
  & \stageval{.8422}{+1.95}
  & \stageval{.9129}{+2.10}
  & \stageval{.0532}{-0.72}\\
\midrule
\multicolumn{5}{c}{NC4K (4,121)}\\
\midrule
Baseline             & .8541 & .8272 & .9055 & .0497\\
SFT-Discovery        & .8835 & .8652 & .9325 & .0351\\
CamoPoint-Discovery  & .8879 & .8719 & .9365 & .0330\\
CamoPoint-Inspection
  & \stageval{.8946}{+0.68}
  & \stageval{.8770}{+0.51}
  & \stageval{.9419}{+0.54}
  & \stageval{.0305}{-0.25}\\
\bottomrule
\end{tabularx}
\endgroup
\end{table}
    
\begin{table}[!t]
\centering
\caption{Comparison on ECSSD. \textbf{Bold} indicates the best results among the zero-shot methods.}
\label{tab:sod}
\begingroup
\footnotesize
\setlength{\tabcolsep}{1.8pt}
\renewcommand{\arraystretch}{1.0}
\begin{tabular*}{\columnwidth}
{@{\extracolsep{\fill}}lc*{4}{c}@{}}
\toprule
Method (Params.) & Stage
& $S_\alpha\!\uparrow$
& $F_\beta^w\!\uparrow$
& $\Emean\!\uparrow$
& MAE$\!\downarrow$\\
\midrule
\multicolumn{6}{@{}l}{\textbf{Dedicated SOD networks (Full fine-tuning)}}\\
\addlinespace[1pt]
MENet~\cite{wang2023menet}
& -- & .928 & .920 & .951 & .031\\
ISNet~\cite{zhu2024isnet}
& -- & .929 & .917 & .951 & .032\\
PDFNet~\cite{ke2025pdfnet}
& -- & .948 & .952
& .970 & .019\\
\midrule
\multicolumn{6}{@{}l}
{\textbf{MLLM--SAM pipeline (Zero-shot)}}\\
\addlinespace[1pt]
\multirow[c]{2}{*}{%
  \shortstack[l]{%
    InternVL3.5-8B~\cite{internvl352025}\\
    {\scriptsize (8B)}%
  }%
}
& D   & .879 & .884 & .909 & .054\\
& D+I & .888 & .890 & .917 & .049\\
\multirow[c]{2}{*}{%
  \shortstack[l]{%
    Qwen3-VL-8B-Instruct~\cite{bai2025qwen3vl}\\
    {\scriptsize (8B)}%
  }%
}
& D & .827 & .807 & .852 & .076\\
& D+I & .847 & .828 & .872 & .066\\
\multirow[c]{2}{*}{%
  \shortstack[l]{%
    \textbf{CamoPoint}\\
    {\scriptsize (8B)}%
  }%
}
& D & .906 & .917 & .936 & .041\\
& D+I & \textbf{.930} & \textbf{.938} & \textbf{.957} & \textbf{.028}\\
\bottomrule
\end{tabular*}
\endgroup

\par\vspace{11pt}

\caption{Comparison on VIAC. \textbf{Bold} indicates the best results among the zero-shot methods. $E_\phi^a$ denotes adaptive E-measure.}
\label{tab:viac}
\begingroup
\footnotesize
\setlength{\tabcolsep}{1.8pt}
\renewcommand{\arraystretch}{1.0}
\begin{tabular*}{\columnwidth}
{@{\extracolsep{\fill}}lc*{4}{c}@{}}
\toprule
Method (Params.) & Stage
& $S_\alpha\!\uparrow$
& $F_\beta^w\!\uparrow$
& $E_\phi^a\!\uparrow$
& MAE$\!\downarrow$\\
\midrule
\multicolumn{6}{@{}l}{\textbf{Methods trained on VIAC (Full fine-tuning)}}\\
\addlinespace[1pt]
HitNet~\cite{hu2023hitnet} & -- & .930 & .920 & .982 & .011\\
SPNet~\cite{zhang2023spnet} & -- & .929 & .923 & .980 & .011\\
CGFINet~\cite{liu2026viac} & -- & .932 & .925 & .986 & .011\\
\midrule
\multicolumn{6}{@{}l}{\textbf{MLLM--SAM pipeline (Zero-shot)}}\\
\addlinespace[1pt]
\multirow[c]{2}{*}{%
  \shortstack[l]{%
    InternVL3.5-8B~\cite{internvl352025}\\
    {\scriptsize (8B)}%
  }%
}
& D   & .600 & .509 & .664 & .213\\
& D+I & .612 & .516 & .697 & .208\\
\multirow[c]{2}{*}{%
  \shortstack[l]{%
    Qwen3-VL-8B-Instruct~\cite{bai2025qwen3vl}\\
    {\scriptsize (8B)}%
  }%
}
& D & .786 & .753 & .834 & .080\\
& D+I & .795 & .756 & .852 & .073\\
\multirow[c]{2}{*}{%
  \shortstack[l]{%
    \textbf{CamoPoint}\\
    {\scriptsize (8B)}%
  }%
}
& D & .847 & .825 & .895 & .037\\
& D+I & \textbf{.853} & \textbf{.832} & \textbf{.902} & \textbf{.034}\\
\bottomrule
\end{tabular*}
\endgroup

\end{table}

\begin{figure}[!t]
\centering
\includegraphics[width=\linewidth]
{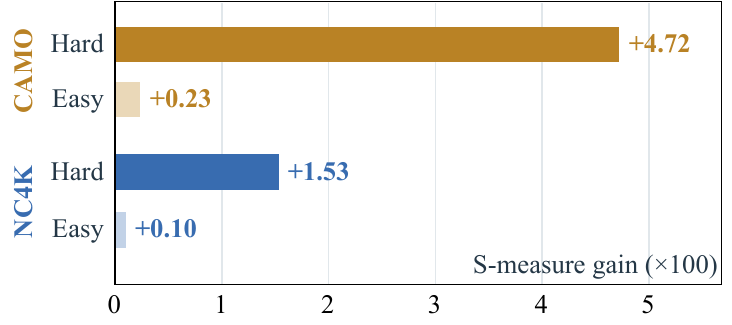}
\caption{Inspection gains on hard and easy subsets defined by the average per-image IoU rank across five unadapted MLLM--SAM baselines. Bars show the change in mean $S_\alpha$ from Discover to Inspect, multiplied by 100.}
\label{fig:difficulty-gain}

\par\vspace{10pt}

\includegraphics[width=\linewidth]
{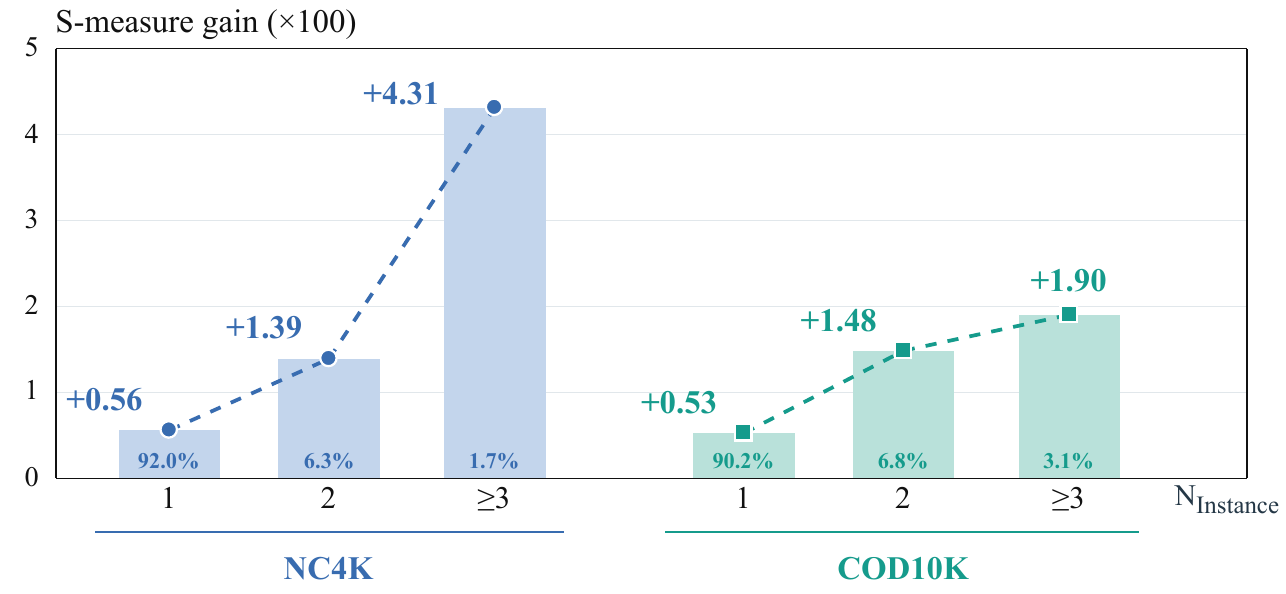}
\caption{Inspection gains across object counts on NC4K and COD10K. Bar heights show the increase in mean $S_\alpha$ from Discovery to Inspection, multiplied by 100. Percentages at the bottom of the bars indicate the proportion of images in each group.}
\label{fig:instance-gain}

\end{figure}

\paragraph{Qualitative Analysis.}
\Cref{fig:qualitative} compares CamoPoint with SENet, DeepSeek, Seg-R1, and the Qwen3-VL--SAM baseline. In these examples, CamoPoint produces masks that more closely match the ground truth. It recovers foreground regions missed by several compared methods (rows 1 and 5) and better preserves the shape (row 2) and suppresses background (rows 3--4). These examples illustrate its ability to recover missed foreground and reduce false foreground predictions.

\paragraph{Contributions of the Learning Stages.}
\Cref{tab:stages} evaluates the contributions of SFT-Discovery, CamoPoint-Discovery, and CamoPoint-Inspection on in-domain CAMO and out-of-domain NC4K. All four metrics improve progressively across the learning stages on both datasets. These results support the complementary roles of supervised initialization, discovery optimization, and mask-aware refinement.

\paragraph{Zero-shot Transfer.}
We evaluate CamoPoint on ECSSD~\cite{yan2013ecssd} by changing the prompt to SOD. In \Cref{tab:sod}, CamoPoint outperforms the zero-shot MLLM-SAM pipelines at both D and D+I stages, and inspection further improves all four metrics. Its final performance exceeds MENet and ISNet.  We also evaluate CamoPoint on VIAC~\cite{liu2026viac} using paired visible and infrared images. In \Cref{tab:viac}, CamoPoint outperforms the zero-shot MLLM-SAM pipelines at both D and D+I stages, and inspection improves all four metrics. These results support the zero-shot transfer to visible--infrared camouflage scenes. Descriptions of the transfer datasets, additional transfer results and qualitative comparisons are provided in the supplementary material \textcolor{red}{Sec.~B.1} and \textcolor{red}{~B.2}.

\begin{figure}[!t]
\centering

\begin{minipage}[t]{\columnwidth}
\vspace{0pt}
\centering
\captionsetup{hypcap=false}

\includegraphics[width=0.98\linewidth]
{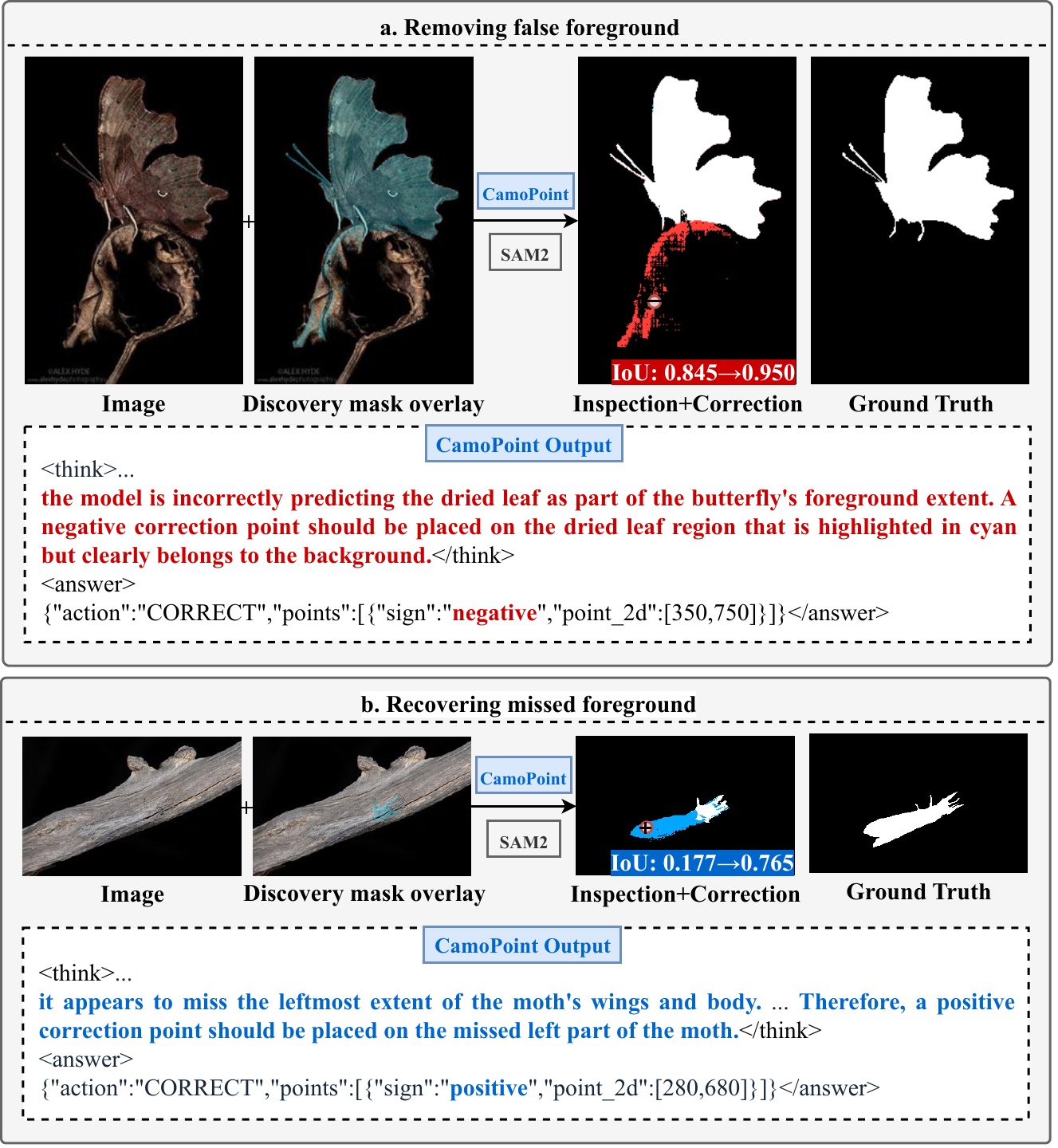}
\captionof{figure}{How mask-aware corrective points work.
Red and blue highlight successfully removed false foreground
and recovered foreground, respectively.}
\label{fig:correction}

\par\vspace{8pt}

\begingroup
\centering
\captionof{table}{Inspection controls on CAMO and NC4K.}
\label{tab:inspection-controls}
\footnotesize
\setlength{\tabcolsep}{2pt}
\begin{tabular*}{\columnwidth}
{@{\extracolsep{\fill}}lrrrr@{}}
\toprule
Setting
& $S_\alpha\uparrow$
& $F_\beta^w\uparrow$
& $E_\phi^{\mathrm{mean}}\uparrow$
& MAE$\downarrow$\\
\midrule
\multicolumn{5}{c}{CAMO (250)}\\
\midrule
CamoPoint-Discovery
& .8412 & .8227 & .8919 & .0604\\
SAM2 re-invocation
& .8513 & .8330 & .9025 & .0553\\
Inspect without inspection RL
& .8514 & .8358 & .9070 & .0563\\
Inspect with inspection RL
& \textbf{.8576} & \textbf{.8422}
& \textbf{.9129} & \textbf{.0532}\\
\midrule
\multicolumn{5}{c}{NC4K (4,121)}\\
\midrule
CamoPoint-Discovery
& .8879 & .8719 & .9365 & .0330\\
SAM2 re-invocation
& .8930 & .8769 & .9395 & .0312\\
Inspect without inspection RL
& .8928 & .8753 & .9404 & .0309\\
Inspect with inspection RL
& \textbf{.8946} & \textbf{.8770}
& \textbf{.9419} & \textbf{.0305}\\
\bottomrule
\end{tabular*}\par
\endgroup
\end{minipage}
\end{figure}

\begin{figure}[!t]
\centering
\begin{minipage}[t]{\columnwidth}
\vspace{0pt}
\centering
\captionsetup{hypcap=false}

\begingroup
\centering
\captionof{table}{Inspection behavior on CAMO and NC4K.
Top: action rates (\%) over each full test set and mean
initial $S_\alpha$ for each action.
Bottom: Hit and Better (\%) on images where both models
produce valid CORRECT outputs, indicating at least one
polarity-matched error-region hit and an improvement in
$S_\alpha$, respectively. For SAM2 re-invocation, CORRECT
denotes an unconditional refinement call on every image.}
\label{tab:inspection-behavior}
\vspace{2pt}
\footnotesize
\setlength{\tabcolsep}{1pt}

\begin{tabular*}{\columnwidth}
{@{\extracolsep{\fill}}lrrrr@{}}
\toprule
Model & STOP & CORRECT
& $S_\alpha^{\mathrm{STOP}}$
& $S_\alpha^{\mathrm{CORRECT}}$\\
\midrule
\multicolumn{5}{c}{CAMO (250)}\\
\midrule
SAM2 re-invocation
& -- & 100.00 & -- & .8412\\
CamoPoint-Discovery
& 14.40 & 84.00 & .8981 & .8304\\
CamoPoint-Inspection
& 2.40 & 96.80 & .9212 & .8385\\
\midrule
\multicolumn{5}{c}{NC4K (4,121)}\\
\midrule
SAM2 re-invocation
& -- & 100.00 & -- & .8879\\
CamoPoint-Discovery
& 14.05 & 84.71 & .9155 & .8832\\
CamoPoint-Inspection
& 2.72 & 97.06 & .9158 & .8871\\
\bottomrule
\end{tabular*}\par

\smallskip
\begingroup
\renewcommand{\arraystretch}{0.95}
\begin{tabular*}{0.82\columnwidth}
{@{\extracolsep{\fill}}lrr@{}}
\toprule
Model & Hit$\uparrow$ & Better$\uparrow$\\
\midrule
\multicolumn{3}{c}{CAMO (208 shared CORRECT)}\\
\midrule
SAM2 re-invocation & -- & 55.77\\
CamoPoint-Discovery & 25.96 & 56.73\\
CamoPoint-Inspection & \textbf{30.77} & \textbf{57.69}\\
\midrule
\multicolumn{3}{c}{NC4K (3,456 shared CORRECT)}\\
\midrule
SAM2 re-invocation & -- & 56.02\\
CamoPoint-Discovery & 17.56 & 55.90\\
CamoPoint-Inspection & \textbf{21.33} & \textbf{58.80}\\
\bottomrule
\end{tabular*}\par
\endgroup
\endgroup

\par\vspace{8pt}

\begingroup
\centering
\captionof{table}{Reward ablations on CAMO.}
\label{tab:reward-ablation}
\vspace{5pt}
\footnotesize
\setlength{\tabcolsep}{2pt}
\begin{tabular*}{\columnwidth}
{@{\extracolsep{\fill}}lrrrr@{}}
\toprule
Reward variant
& $S_\alpha\uparrow$
& $F_\beta^w\uparrow$
& $E_\phi^{\mathrm{mean}}\uparrow$
& MAE$\downarrow$\\
\midrule
\multicolumn{5}{c}{RL-Discovery}\\
\midrule
SFT-Discovery
& .8289 & .8083 & .8833 & .0679\\
$w.\ \mathit{mask}$
& .8346 & .8160 & .8838 & .0672\\
$w.\ \mathit{point}$
& .8340 & .8127 & .8853 & .0625\\
$w.\ \mathit{mask}+\mathit{point}-\mathit{cov}$
& .8406 & .8215 & .8895 & .0642\\
$w.\ \mathit{mask}+\mathit{point}-\mathit{band}$
& .8382 & .8191 & .8885 & .0643\\
$w.\ \mathit{mask}+\mathit{point}$
& \textbf{.8412} & \textbf{.8227}
& \textbf{.8919} & \textbf{.0604}\\
\midrule
\multicolumn{5}{c}{RL-Inspection}\\
\midrule
CamoPoint-Discovery
& .8412 & .8227 & .8919 & .0604\\
$w.\ \Delta\mathit{mask}$
& .8549 & .8380 & .9107 & .0554\\
$w.\ \mathit{point}$
& .8508 & .8321 & .9040 & .0582\\
$w.\ \Delta\mathit{mask}+\mathit{point}$
& \textbf{.8576} & \textbf{.8422}
& \textbf{.9129} & \textbf{.0532}\\
\bottomrule
\end{tabular*}\par
\endgroup

\end{minipage}
\end{figure}

\subsection{Analysis of Mask-Aware Inspection}
\label{sec:hard}

\paragraph{Larger inspection gains on difficult images.}
We analyze in-domain CAMO and out-of-domain NC4K by ranking images according to the average binary-IoU rank across the five unadapted MLLM--SAM baselines~\cite{internvl352025,zai2026glm53flash,xiaomi2026mimov26flash,bai2025qwen3vl,deepseek2026v41flash}. Using images with predictions from all five models, we select the lowest- and highest-performing groups, each comprising 20\% of the original test-set size: 50 images for CAMO and 824 for NC4K.

As shown in \Cref{fig:difficulty-gain}, inspection yields larger mean $S_\alpha$ improvements on the hard subsets of both datasets, while changes on the easy subsets are small. These results suggest that mask-aware inspection provides greater benefits on images identified as difficult by multiple baseline models, across both in-domain and out-of-domain data.

\paragraph{Larger inspection gains on multi-object images.}
To examine how inspection gains vary with object count, we partition the in-domain COD10K and out-of-domain NC4K test sets into images containing one, two, or at least three objects, using ground-truth instance annotations.

As shown in \Cref{fig:instance-gain}, the mean improvement in $S_\alpha$ from Discovery to Inspection increases with object count. This trend suggests that mask-aware inspection is particularly beneficial in multi-object scenes. Qualitative examples for the difficult-image and multi-object analyses are in the supplementary material \textcolor{red}{Secs.~B.4} and \textcolor{red}{~B.5}.

\paragraph{How mask-aware corrective points work.}
\Cref{fig:correction} illustrates how Inspection addresses errors remaining after Discovery. The two cases illustrate complementary corrections. In the example (a), the model identifies a dried leaf incorrectly included in the butterfly mask and places a negative point in this false-foreground region. In the example (b), it identifies an omitted part of the moth and places a positive point in the missed foreground. Cumulative replays of selected points from one inspection output are provided in the supplementary material \textcolor{red}{Sec.~B.6}.

\subsection{Ablation Study}
\label{sec:ablations}

\paragraph{Contribution of inspection training.}
To distinguish learned correction from the effect of an additional segmentation call, we compare four settings using the same discovery points and initial masks on CAMO and NC4K: the original discovery prediction; a second SAM2 call with the initial points and mask logits but no new points; inspection using the CamoPoint-Discovery checkpoint without inspection training; and the complete CamoPoint-Inspection. 

As shown in \Cref{tab:inspection-controls}, SAM2 re-invocation alone improves segmentation. Without inspection training, corrective points yield mixed results relative to this control, whereas CamoPoint-Inspection improves all four metrics over both controls. These results support the benefit of inspection training in generating effective corrective prompts.

\paragraph{Analysis of inspection actions.}
\Cref{tab:inspection-behavior} summarizes inspection action
on CAMO and NC4K. Compared with CamoPoint-Discovery,
CamoPoint-Inspection stops less frequently, and its STOP
subset has higher mean initial $S_\alpha$. 

On the shared CORRECT subsets, CamoPoint-Inspection improves
error-region targeting over CamoPoint-Discovery and achieves
a higher proportion of $S_\alpha$ improvements than both
CamoPoint-Discovery and SAM2 re-invocation. Qualitative comparisons using the same initial masks are provided in the supplementary material \textcolor{red}{Sec.~B.3}.

\paragraph{Effectiveness of the discovery reward.}
As shown in \Cref{tab:reward-ablation}, combining the mask and point rewards achieves the best results across all four metrics on CAMO. These results support the complementary roles of mask-level feedback and point-level supervision. Removing either positive-point coverage or exterior-boundary placement reduces performance across all four metrics, supporting the inclusion of both spatial constraints.

\paragraph{Effectiveness of the inspection reward.}
As shown in \Cref{tab:reward-ablation}, combining the signed mask-improvement reward and the point reward achieves the best results across all four metrics on CAMO. These results support the complementary roles of segmentation feedback and error-region point supervision in learning corrective prompts.

\section{Conclusion}
We propose CamoPoint, a framework for learning mask-aware corrective point prompting for COD with a frozen SAM2. It learns initial discovery prompts and mask-conditioned corrective prompts, with inspection training guided by segmentation improvement and error-region point placement. Experiments on three COD benchmarks show that CamoPoint
outperforms the evaluated MLLM--SAM baselines and most of
the compared dedicated COD networks. Inspection provides further refinement, with larger average gains on the evaluated baseline-defined hard subsets and higher object-count groups. Evaluations on ECSSD and VIAC demonstrate transfer to SOD and visible--infrared COD without additional training.

{\small
\bibliographystyle{\projectroot ieeenat_fullname}
\bibliography{\projectroot IEEEabrv,\projectroot references}

\begin{thebibliography}{57}
\providecommand{\natexlab}[1]{#1}
\providecommand{\url}[1]{\texttt{#1}}
\expandafter\ifx\csname urlstyle\endcsname\relax
  \providecommand{\doi}[1]{doi: #1}\else
  \providecommand{\doi}{doi: \begingroup \urlstyle{rm}\Url}\fi

\bibitem[Bai et~al.(2025)]{bai2025qwen3vl}
Shuai Bai et~al.
\newblock {Qwen3-VL} technical report.
\newblock arXiv preprint arXiv:2511.21631, 2025.

\bibitem[Chen et~al.(2025{\natexlab{a}})Chen, Wei, Guo, and Gao]{chen2024samcod}
Huafeng Chen, Pengxu Wei, Guangqian Guo, and Shan Gao.
\newblock {SAM-COD}: {SAM}-guided unified framework for weakly-supervised camouflaged object detection.
\newblock In \emph{Computer Vision -- ECCV 2024}, pages 315--331. Springer, 2025{\natexlab{a}}.

\bibitem[Chen et~al.(2023)Chen, Zhu, Ding, Cao, Wang, Zhang, Li, Sun, Zang, and Mao]{chen2023samadapter}
Tianrun Chen, Lanyun Zhu, Chaotao Ding, Runlong Cao, Yan Wang, Shangzhan Zhang, Zejian Li, Lingyun Sun, Ying Zang, and Papa Mao.
\newblock {SAM-Adapter}: Adapting segment anything in underperformed scenes.
\newblock In \emph{Proc. IEEE/CVF Int. Conf. Comput. Vis. Workshops}, pages 3359--3367, 2023.

\bibitem[Chen et~al.(2025{\natexlab{b}})Chen, Ren, Dai, Stathaki, and Liu]{chen2025adaptive}
Xuehan Chen, Guangyu Ren, Tianhong Dai, Tania Stathaki, and Hengyan Liu.
\newblock {Enhancing Prompt Generation with Adaptive Refinement for Camouflaged Object Detection}.
\newblock In \emph{Proc. IEEE Int. Conf. Comput. Vis.}, pages 20672--20682, 2025{\natexlab{b}}.

\bibitem[{DeepSeek-AI}(2026)]{deepseek2026v41flash}
{DeepSeek-AI}.
\newblock {DeepSeek-V4.1-Flash}.
\newblock Official model release, 2026.
\newblock Accessed November 6, 2026.

\bibitem[Du et~al.(2026)Du, Li, Fan, Zhang, Pan, and Zhang]{du2026samveteran}
Tianyuan Du, Haopeng Li, Zhen Fan, Jiarui Zhang, Panwang Pan, and Yang Zhang.
\newblock {SAM-Veteran}: An {MLLM}-based human-like {SAM} agent for reasoning segmentation.
\newblock In \emph{International Conference on Learning Representations}, 2026.

\bibitem[Fan et~al.(2017)Fan, Cheng, Liu, Li, and Borji]{fan2017smeasure}
Deng-Ping Fan, Ming-Ming Cheng, Yun Liu, Tao Li, and Ali Borji.
\newblock Structure-measure: A new way to evaluate foreground maps.
\newblock In \emph{Proc. IEEE Int. Conf. Comput. Vis.}, pages 4548--4557, 2017.

\bibitem[Fan et~al.(2018)Fan, Gong, Cao, Ren, Cheng, and Borji]{fan2018emeasure}
Deng-Ping Fan, Cheng Gong, Yang Cao, Bo Ren, Ming-Ming Cheng, and Ali Borji.
\newblock Enhanced-alignment measure for binary foreground map evaluation.
\newblock In \emph{Proc. Int. Joint Conf. Artif. Intell.}, pages 698--704, 2018.

\bibitem[Fan et~al.(2020)Fan, Ji, Sun, Cheng, Shen, and Shao]{fan2020cod}
Deng-Ping Fan, Ge-Peng Ji, Guolei Sun, Ming-Ming Cheng, Jianbing Shen, and Ling Shao.
\newblock Camouflaged object detection.
\newblock In \emph{Proc. IEEE Conf. Comput. Vis. Pattern Recognit.}, pages 2777--2787, 2020.

\bibitem[Fang et~al.(2025)Fang, Chen, Wang, Jiang, Ma, and Wang]{fang2025epfdnet}
Xian Fang, Jiatong Chen, Yaming Wang, Mingfeng Jiang, Jianhua Ma, and Xin Wang.
\newblock {EPFDNet}: Camouflaged object detection with edge perception in frequency domain.
\newblock \emph{Image Vis. Comput.}, 154:\penalty0 105358, 2025.

\bibitem[Gao et~al.(2024)Gao, Zhang, Yan, and Lu]{gao2024mdsam}
Shixuan Gao, Pingping Zhang, Tianyu Yan, and Huchuan Lu.
\newblock Multi-scale and detail-enhanced segment anything model for salient object detection.
\newblock In \emph{Proc. ACM Int. Conf. Multimedia}, pages 9894--9903, 2024.

\bibitem[Hao et~al.(2025)Hao, Yu, Liu, Xu, Yue, and Yang]{hao2025senet}
Chao Hao, Zitong Yu, Xin Liu, Jun Xu, Huanjing Yue, and Jingyu Yang.
\newblock A simple yet effective network based on vision transformer for camouflaged object and salient object detection.
\newblock \emph{{IEEE} Trans. Image Process.}, 34:\penalty0 608--622, 2025.

\bibitem[He et~al.(2025)He, Zhang, Gao, Li, Hong, Chen, Jiang, Fu, and Zhang]{he2025rsagent}
Xingqi He, Yujie Zhang, Shuyong Gao, Wenjie Li, Lingyi Hong, Mingxi Chen, Kaixun Jiang, Jiyuan Fu, and Wenqiang Zhang.
\newblock {RSAgent}: Learning to reason and act for text-guided segmentation via multi-turn tool invocations, 2025.

\bibitem[Hu et~al.(2022)Hu, Shen, Wallis, Allen-Zhu, Li, Wang, Wang, and Chen]{hu2021lora}
Edward~J. Hu, Yelong Shen, Phillip Wallis, Zeyuan Allen-Zhu, Yuanzhi Li, Shean Wang, Lu Wang, and Weizhu Chen.
\newblock {LoRA}: Low-rank adaptation of large language models.
\newblock In \emph{Proc. Int. Conf. Learn. Represent.}, 2022.

\bibitem[Hu et~al.(2024{\natexlab{a}})Hu, Lin, Gong, and Cai]{hu2024gensam}
Jian Hu, Jiayi Lin, Shaogang Gong, and Weitong Cai.
\newblock Relax image-specific prompt requirement in {SAM}: A single generic prompt for segmenting camouflaged objects.
\newblock In \emph{Proc. AAAI Conf. Artif. Intell.}, pages 12511--12518, 2024{\natexlab{a}}.

\bibitem[Hu et~al.(2024{\natexlab{b}})Hu, Lin, Yan, and Gong]{hu2024promac}
Jian Hu, Jiayi Lin, Junchi Yan, and Shaogang Gong.
\newblock Leveraging hallucinations to reduce manual prompt dependency in promptable segmentation.
\newblock In \emph{Proc. Adv. Neural Inf. Process. Syst.}, pages 107171--107197, 2024{\natexlab{b}}.

\bibitem[Hu et~al.(2023)Hu, Wang, Qin, Dai, Ren, Luo, Tai, and Shao]{hu2023hitnet}
Xiaobin Hu, Shuo Wang, Xuebin Qin, Hang Dai, Wenqi Ren, Donghao Luo, Ying Tai, and Ling Shao.
\newblock {High-resolution Iterative Feedback Network for Camouflaged Object Detection}.
\newblock In \emph{Proc. AAAI Conf. Artif. Intell.}, pages 881--889, 2023.

\bibitem[Huang et~al.(2025)Huang, Xu, Zhou, Liu, Xiao, Ou, Ji, Li, and Yuan]{huang2025samr1}
Jiaqi Huang, Zunnan Xu, Jun Zhou, Ting Liu, Yicheng Xiao, Mingwen Ou, Bowen Ji, Xiu Li, and Kehong Yuan.
\newblock {SAM-R1}: Leveraging {SAM} for reward feedback in multimodal segmentation via reinforcement learning.
\newblock In \emph{Adv. Neural Inf. Process. Syst.}, pages 138362--138383. Curran Associates, Inc., 2025.

\bibitem[Ji et~al.(2023)Ji, Fan, Chou, Dai, Liniger, and Van~Gool]{ji2023dgnet}
Ge-Peng Ji, Deng-Ping Fan, Yu-Cheng Chou, Dengxin Dai, Alexander Liniger, and Luc Van~Gool.
\newblock Deep gradient learning for efficient camouflaged object detection.
\newblock \emph{Mach. Intell. Res.}, 20\penalty0 (1):\penalty0 92--108, 2023.

\bibitem[Jia et~al.(2022)Jia, Yao, Liu, Fan, Liu, and Luo]{jia2022segmar}
Qi Jia, Shuilian Yao, Yu Liu, Xin Fan, Risheng Liu, and Zhongxuan Luo.
\newblock Segment, magnify and reiterate: Detecting camouflaged objects the hard way.
\newblock In \emph{Proc. IEEE Conf. Comput. Vis. Pattern Recognit.}, pages 4713--4722, 2022.

\bibitem[Jiang et~al.(2026)Jiang, Li, Xu, Sun, Ding, Dong, Cai, Zhang, and Yin]{jiang2026ibisagent}
Yankai Jiang, Qiaoru Li, Binlu Xu, Haoran Sun, Chao Ding, Junting Dong, Yuxiang Cai, Xuhong Zhang, and Jianwei Yin.
\newblock {IBISAgent}: Reinforcing pixel-level visual reasoning in {MLLMs} for universal biomedical object referring and segmentation, 2026.

\bibitem[Ke et~al.(2025)Ke, Zhou, and Niu]{ke2025pdfnet}
Xiao Ke, Weijie Zhou, and Yuzhen Niu.
\newblock Projection, interaction and fusion: A progressive difference fusion network for salient object detection.
\newblock In \emph{Proc. Int. Joint Conf. Artif. Intell.}, pages 1296--1304, 2025.

\bibitem[Khan et~al.(2025)Khan, Ullah, and Munir]{khan2025litecod}
Abbas Khan, Hayat Ullah, and Arslan Munir.
\newblock {LiteCOD}: Lightweight camouflaged object detection via holistic understanding of local-global features and multi-scale fusion.
\newblock \emph{{AI}}, 6\penalty0 (9):\penalty0 197, 2025.

\bibitem[Kirillov et~al.(2023)Kirillov, Mintun, Ravi, Mao, Rolland, Gustafson, Xiao, Whitehead, Berg, Lo, Doll{\'a}r, and Girshick]{kirillov2023sam}
Alexander Kirillov, Eric Mintun, Nikhila Ravi, Hanzi Mao, Chloe Rolland, Laura Gustafson, Tete Xiao, Spencer Whitehead, Alexander~C. Berg, Wan-Yen Lo, Piotr Doll{\'a}r, and Ross Girshick.
\newblock Segment anything.
\newblock In \emph{Proc. IEEE/CVF Int. Conf. Comput. Vis.}, pages 4015--4026, 2023.

\bibitem[Le et~al.(2019)Le, Nguyen, Nie, Tran, and Sugimoto]{le2019camo}
Trung-Nghia Le, Tam~V. Nguyen, Zhongliang Nie, Minh-Triet Tran, and Akihiro Sugimoto.
\newblock Anabranch network for camouflaged object segmentation.
\newblock \emph{Comput. Vis. Image Underst.}, 184:\penalty0 45--56, 2019.

\bibitem[Li et~al.(2026{\natexlab{a}})Li, Huang, Guo, Wang, and Zhang]{li2026same}
Ziming Li, Jiatan Huang, Xiaoguang Guo, Guiling Wang, and Chuxu Zhang.
\newblock Same signal, opposite meaning: Direction-informed adaptive learning for {LLM} agents.
\newblock In \emph{Advances in Neural Information Processing Systems}, 2026{\natexlab{a}}.
\newblock Accepted for publication.

\bibitem[Li et~al.(2026{\natexlab{b}})Li, Wu, Wang, Li, Tian, Bi, Ma, Ye, and Zhang]{li2026graph}
Ziming Li, Xiao-Ming Wu, Zehong Wang, Jiazheng Li, Yijun Tian, Jinhe Bi, Yunpu Ma, Yanfang Ye, and Chuxu Zhang.
\newblock Graph is a substrate across data modalities.
\newblock In \emph{Proceedings of the 43rd International Conference on Machine Learning}, pages 71285--71306. PMLR, 2026{\natexlab{b}}.

\bibitem[Liu et~al.(2026)Liu, Wang, Yan, Sun, and Hu]{liu2026viac}
Cheng Liu, Zheng Wang, Xinyu Yan, Meijun Sun, and Qinghua Hu.
\newblock Visible-infrared camouflaged object detection.
\newblock \emph{IEEE Trans. Circuits Syst. Video Technol.}, 36\penalty0 (2):\penalty0 1716--1728, 2026.

\bibitem[Liu et~al.(2025)Liu, Peng, Zhong, Yue, Lu, Yu, and Jia]{liu2025segzero}
Yuqi Liu, Bohao Peng, Zhisheng Zhong, Zihao Yue, Fanbin Lu, Bei Yu, and Jiaya Jia.
\newblock {Seg-Zero}: Reasoning-chain guided segmentation via cognitive reinforcement.
\newblock arXiv preprint arXiv:2503.06520, 2025.

\bibitem[Lv et~al.(2021)Lv, Zhang, Dai, Li, Liu, Barnes, and Fan]{lv2021nc4k}
Yunqiu Lv, Jing Zhang, Yuchao Dai, Aixuan Li, Bowen Liu, Nick Barnes, and Deng-Ping Fan.
\newblock Simultaneously localize, segment and rank the camouflaged objects.
\newblock In \emph{Proc. IEEE Conf. Comput. Vis. Pattern Recognit.}, pages 11591--11601, 2021.

\bibitem[Ma et~al.(2025)Ma, Lu, Liu, Duan, Kang, and Li]{ma2025sarvlm}
Qiwei Ma, Xukun Lu, Wang Liu, Puhong Duan, Xudong Kang, and Shutao Li.
\newblock {SARVLM}: A vision language foundation model for semantic understanding in {SAR} imagery.
\newblock \emph{arXiv preprint arXiv:2510.22665}, 2025.

\bibitem[Ma et~al.(2026)Ma, Qiu, Cheng, Zhang, Duan, Yang, Kang, and Li]{ma2026remoteunderstanding}
Qiwei Ma, Chunping Qiu, Xinjun Cheng, Xiaoyu Zhang, Puhong Duan, Ke Yang, Xudong Kang, and Shutao Li.
\newblock Multimodal large language models for remote sensing image understanding: Domain-specific or general-purpose?
\newblock \emph{arXiv preprint arXiv:2607.20284}, 2026.

\bibitem[Margolin et~al.(2014)Margolin, Zelnik-Manor, and Tal]{margolin2014weightedf}
Ran Margolin, Lihi Zelnik-Manor, and Ayellet Tal.
\newblock How to evaluate foreground maps?
\newblock In \emph{Proc. IEEE Conf. Comput. Vis. Pattern Recognit.}, pages 248--255, 2014.

\bibitem[Mei et~al.(2021)Mei, Ji, Wei, Yang, Wei, and Fan]{mei2021pfnet}
Haiyang Mei, Ge-Peng Ji, Ziqi Wei, Xin Yang, Xiaopeng Wei, and Deng-Ping Fan.
\newblock Camouflaged object segmentation with distraction mining.
\newblock In \emph{Proc. IEEE Conf. Comput. Vis. Pattern Recognit.}, pages 8772--8781, 2021.

\bibitem[Pang et~al.(2022)Pang, Zhao, Xiang, Zhang, and Lu]{pang2022zoomnet}
Youwei Pang, Xiaoqi Zhao, Tian-Zhu Xiang, Lihe Zhang, and Huchuan Lu.
\newblock Zoom in and out: A mixed-scale triplet network for camouflaged object detection.
\newblock In \emph{Proc. IEEE Conf. Comput. Vis. Pattern Recognit.}, pages 2160--2170, 2022.

\bibitem[Pang et~al.(2024)Pang, Zhao, Xiang, Zhang, and Lu]{pang2024zoomnext}
Youwei Pang, Xiaoqi Zhao, Tian-Zhu Xiang, Lihe Zhang, and Huchuan Lu.
\newblock {ZoomNeXt}: A unified collaborative pyramid network for camouflaged object detection.
\newblock \emph{{IEEE} Trans. Pattern Anal. Mach. Intell.}, 2024.

\bibitem[Ravi et~al.(2025)Ravi, Gabeur, Hu, Hu, Ryali, Ma, Khedr, R{\"a}dle, Rolland, Gustafson, Mintun, Pan, Alwala, Carion, Wu, Girshick, Doll{\'a}r, and Feichtenhofer]{ravi2024sam2}
Nikhila Ravi, Valentin Gabeur, Yuan-Ting Hu, Ronghang Hu, Chaitanya Ryali, Tengyu Ma, Haitham Khedr, Roman R{\"a}dle, Chloe Rolland, Laura Gustafson, Eric Mintun, Junting Pan, Kalyan~Vasudev Alwala, Nicolas Carion, Chao-Yuan Wu, Ross Girshick, Piotr Doll{\'a}r, and Christoph Feichtenhofer.
\newblock {SAM 2}: Segment anything in images and videos.
\newblock In \emph{Proc. Int. Conf. Learn. Represent.}, pages 28085--28128, 2025.

\bibitem[Shao et~al.(2024)Shao, Wang, Zhu, Xu, Song, Bi, Zhang, Zhang, Li, Wu, and Guo]{shao2024deepseekmath}
Zhihong Shao, Peiyi Wang, Qihao Zhu, Runxin Xu, Junxiao Song, Xiao Bi, Haowei Zhang, Mingchuan Zhang, Y.~K. Li, Y. Wu, and Daya Guo.
\newblock {DeepSeekMath}: Pushing the limits of mathematical reasoning in open language models.
\newblock arXiv preprint arXiv:2402.03300, 2024.

\bibitem[Shi et~al.(2016)Shi, Yan, Xu, and Jia]{yan2013ecssd}
Jianping Shi, Qiong Yan, Li Xu, and Jiaya Jia.
\newblock Hierarchical image saliency detection on extended {CSSD}.
\newblock \emph{IEEE Trans. Pattern Anal. Mach. Intell.}, 38\penalty0 (4):\penalty0 717--729, 2016.

\bibitem[Song et~al.(2023)Song, Li, and Qi]{song2023fdnet}
Yuxuan Song, Xinyue Li, and Lin Qi.
\newblock Camouflaged object detection with feature grafting and distractor aware.
\newblock In \emph{Proc. IEEE Int. Conf. Multimedia Expo}, pages 2459--2464, 2023.

\bibitem[Sun et~al.(2022)Sun, Wang, Chen, and Xiang]{sun2022bgnet}
Yujia Sun, Shuo Wang, Chenglizhao Chen, and Tian-Zhu Xiang.
\newblock {Boundary-Guided Camouflaged Object Detection}.
\newblock In \emph{Proc. Int. Joint Conf. Artif. Intell.}, pages 1335--1341, 2022.

\bibitem[Tan et~al.(2025)Tan, Zhang, Xiong, Zhou, Wang, and Li]{tan2025arguscogito}
Jianwen Tan, Huiyao Zhang, Rui Xiong, Han Zhou, Hongfei Wang, and Ye Li.
\newblock {ArgusCogito}: Chain-of-thought for cross-modal synergy and omnidirectional reasoning in camouflaged object segmentation, 2025.

\bibitem[Tang et~al.(2023)Tang, Xiao, and Li]{tang2023samcod}
Lv Tang, Haoke Xiao, and Bo Li.
\newblock {Can SAM Segment Anything? When SAM Meets Camouflaged Object Detection}.
\newblock arXiv preprint arXiv:2304.04709, 2023.

\bibitem[Wang et~al.(2024)Wang, Yang, Zhang, Wang, and Zheng]{wang2024acod12k}
Liqiong Wang, Jinyu Yang, Yanfu Zhang, Fangyi Wang, and Feng Zheng.
\newblock Depth-aware concealed crop detection in dense agricultural scenes.
\newblock In \emph{Proc. IEEE/CVF Conf. Comput. Vis. Pattern Recognit.}, pages 17201--17211, 2024.

\bibitem[Wang et~al.(2025)Wang, Gao, Gu, Pu, Cui, et~al.]{internvl352025}
Weiyun Wang, Zhangwei Gao, Lixin Gu, Hengjun Pu, Long Cui, et~al.
\newblock {InternVL3.5}: Advancing open-source multimodal models in versatility, reasoning, and efficiency.
\newblock arXiv preprint arXiv:2508.18265, 2025.

\bibitem[Wang et~al.(2023)Wang, Wang, Fan, Wang, and He]{wang2023menet}
Yi Wang, Ruili Wang, Xin Fan, Tianzhu Wang, and Xiangjian He.
\newblock Pixels, regions, and objects: Multiple enhancement for salient object detection.
\newblock In \emph{Proc. IEEE/CVF Conf. Comput. Vis. Pattern Recognit.}, pages 10031--10040, 2023.

\bibitem[{Xiaomi MiMo}(2026)]{xiaomi2026mimov26flash}
{Xiaomi MiMo}.
\newblock {MiMo-V2.6-Flash}.
\newblock Official model documentation, 2026.
\newblock Accessed November 6, 2026.

\bibitem[Yang et~al.(2025)Yang, Wang, Zheng, Chen, Leonardis, and Fan]{yang2025plantcamo}
Jinyu Yang, Qingwei Wang, Feng Zheng, Peng Chen, Ale{\v s} Leonardis, and Deng-Ping Fan.
\newblock {PlantCamo}: Plant camouflage detection.
\newblock \emph{CAAI Artif. Intell. Res.}, 4:\penalty0 9150045, 2025.

\bibitem[Yang et~al.(2026)Yang, Tian, Zhang, and Cao]{yang2026dss}
Yilong Yang, Jianxin Tian, Shengchuan Zhang, and Liujuan Cao.
\newblock Discover, segment, and select: A progressive mechanism for zero-shot camouflaged object segmentation.
\newblock In \emph{Proc. IEEE Conf. Comput. Vis. Pattern Recognit.}, 2026.

\bibitem[You and Wu(2025)]{you2025segr1}
Zuyao You and Zuxuan Wu.
\newblock {Seg-R1}: Segmentation can be surprisingly simple with reinforcement learning.
\newblock arXiv preprint arXiv:2506.22624, 2025.

\bibitem[{Z.ai}(2026)]{zai2026glm53flash}
{Z.ai}.
\newblock {GLM-5.3-Flash}.
\newblock Official model card, 2026.
\newblock Accessed November 6, 2026.

\bibitem[Zhang et~al.(2026)Zhang, Bai, Guo, Tan, Wang, and Li]{zhang2026ipsam}
Huiyao Zhang, Jin Bai, Rui Guo, JianWen Tan, HongFei Wang, and Ye Li.
\newblock {IP-SAM}: Rethinking prompt-conditioned segmentation for prompt-absent deployment.
\newblock \emph{arXiv preprint arXiv:2603.27250}, 2026.

\bibitem[Zhang et~al.(2024{\natexlab{a}})Zhang, Yang, Dai, and Yang]{zhang2024spanet}
Jianhao Zhang, Gang Yang, Xun Dai, and Pengyu Yang.
\newblock {SPANet}: Spatial perceptual activation network for camouflaged object detection.
\newblock \emph{IET Comput. Vis.}, 18\penalty0 (8):\penalty0 1300--1312, 2024{\natexlab{a}}.

\bibitem[Zhang et~al.(2023)Zhang, Wang, and Han]{zhang2023spnet}
Zihao Zhang, Jie Wang, and Yahong Han.
\newblock Saliency prototype for {RGB-D} and {RGB-T} salient object detection.
\newblock In \emph{Proc. ACM Int. Conf. Multimedia}, pages 3696--3705, 2023.

\bibitem[Zhang et~al.(2024{\natexlab{b}})Zhang, Wang, Wang, and Sun]{zhang2024fsanet}
Zejin Zhang, Tao Wang, Jian Wang, and Yao Sun.
\newblock Features split and aggregation network for camouflaged object detection.
\newblock \emph{J. Imaging}, 10\penalty0 (1):\penalty0 24, 2024{\natexlab{b}}.

\bibitem[Zhu et~al.(2024)Zhu, Li, and Guo]{zhu2024isnet}
Ge Zhu, Jinbao Li, and Yahong Guo.
\newblock Separate first, then segment: An integrity segmentation network for salient object detection.
\newblock \emph{Pattern Recognit.}, 150:\penalty0 110328, 2024.

\bibitem[Zhu et~al.(2025)Zhu, Tian, Chen, Zhou, Guo, Liu, Yang, and Shen]{zhu2025segagent}
Muzhi Zhu, Yuzhuo Tian, Hao Chen, Chunluan Zhou, Qingpei Guo, Yang Liu, Ming Yang, and Chunhua Shen.
\newblock {SegAgent}: Exploring pixel understanding capabilities in {MLLMs} by imitating human annotator trajectories.
\newblock In \emph{Proceedings of the IEEE/CVF Conference on Computer Vision and Pattern Recognition}, pages 3686--3696, 2025.

\end{thebibliography}
}

\clearpage
\maketitlesupplementary
\appendix
\raggedbottom

\clubpenalty=10000
\widowpenalty=10000
\brokenpenalty=10000

\makeatletter
\setlength{\@fptop}{0pt}
\setlength{\@fpsep}{12pt}
\setlength{\@fpbot}{0pt plus 1fil}
\setlength{\@dblfptop}{0pt}
\setlength{\@dblfpsep}{12pt}
\setlength{\@dblfpbot}{0pt plus 1fil}
\makeatother
\renewcommand{\topfraction}{0.95}
\renewcommand{\bottomfraction}{0.9}
\renewcommand{\textfraction}{0.05}
\renewcommand{\floatpagefraction}{0.8}
\renewcommand{\dbltopfraction}{0.95}
\renewcommand{\dblfloatpagefraction}{0.8}
\setcounter{topnumber}{3}
\setcounter{bottomnumber}{2}
\setcounter{totalnumber}{5}

\setlength{\intextsep}{10pt}
\setlength{\textfloatsep}{10pt}

\section{Data Construction and Training Splits}
\label{app:data}

\Cref{fig:data-construction-pipeline} summarizes the construction pipeline.

\paragraph{Data sources.}
Our candidate pool covers natural, artificial, and
agricultural camouflage.
ACOD-12K~\cite{wang2024acod12k} contains concealed crops
in dense agricultural scenes, including fruits and
vegetables surrounded by visually similar foliage.
ACOD2K~\cite{song2023fdnet} focuses on artificial camouflage.
CAMO~\cite{le2019camo} includes naturally camouflaged
animals and artificially camouflaged humans, such as
soldiers and body-painted subjects.
COD10K~\cite{fan2020cod} covers diverse camouflaged targets,
including aquatic, terrestrial, and flying animals,
amphibians, and other categories.
PlantCamo~\cite{yang2025plantcamo} focuses on plants
that blend into their natural surroundings.

\paragraph{Quality filtering and supervised split.}
The candidate collection contains 12,753 records before
filtering. We remove exact duplicates within the candidate
pool and matches to benchmark test images using hashes
of decoded RGB pixels and image dimensions.
After additionally excluding unsuccessful prompt-generation records, 10,437 valid examples remain.
We retain 5,092 examples whose MLLM-generated point
prompts produce SAM2 masks with an IoU of at least 0.7
against the ground-truth masks, forming CamoPoint5K.
We split these examples into 4,837 training and 255 validation examples for supervised fine-tuning using a fixed random seed of 42.

\paragraph{Discovery and inspection reinforcement learning.}
We partition the 10,437-record pool into 9,927 training
and 510 validation examples and use the same split
for both discovery RL and inspection RL.
The training split contains the 4,837 SFT training examples
and 5,090 additional examples whose MLLM-induced mask
IoU is below 0.7.
Unlike SFT, both RL stages therefore include examples
that do not pass the generated-mask quality threshold.
For inspection RL, discovery predictions provide
the initial mask states.

To cover both higher- and lower-quality MLLM predictions,
we retain the 255 SFT validation examples and supplement
them with 255 examples whose MLLM-induced mask IoU
is below 0.7.
These additional examples are stratified by IoU interval: 105, 72, and
78 examples are selected from $[0,0.3)$, $[0.3,0.5)$,
and $[0.5,0.7)$, respectively.

\paragraph{Training data of compared methods.}
DGNet~\cite{ji2023dgnet}, FDNet~\cite{song2023fdnet},
HitNet~\cite{hu2023hitnet}, FSANet~\cite{zhang2024fsanet},
MDSAM~\cite{gao2024mdsam}, SPANet~\cite{zhang2024spanet},
EPFDNet~\cite{fang2025epfdnet}, LiteCOD~\cite{khan2025litecod},
and SENet~\cite{hao2025senet} use CAMO-Train
(1,000 images) and COD10K-Train (3,040 images)
for their standard COD experiments.
Seg-R1-7B~\cite{you2025segr1} first undergoes RL
pre-training on DIS5K-TR (3,000 images), followed by
RL on CAMO and COD10K.
The unadapted MLLM baselines receive no
COD-specific fine-tuning in our evaluation.
CamoPoint's training sources and splits are summarized
in \Cref{tab:data}.

\begin{table}[!htbp]
\centering
\supptab{A}{1}
\caption{Source composition and training splits. Discovery RL and inspection RL share the same training and validation splits.}
\label{tab:data}
\begingroup
\footnotesize
\setlength{\tabcolsep}{2.2pt}
\renewcommand{\arraystretch}{1.02}
\begin{tabular*}{\columnwidth}
{@{\extracolsep{\fill}}lrrrr@{}}
\toprule
Source
& SFT train
& SFT val.
& RL train
& RL val.\\
\midrule
ACOD-12K  & 783  & 53  & 4367 & 233 \\
ACOD2K    & 774  & 42  & 1112 & 58  \\
CAMO      & 665  & 27  & 921  & 40  \\
COD10K    & 2140 & 102 & 2669 & 129 \\
PlantCamo & 475  & 31  & 858  & 50  \\
\midrule
Total     & 4837 & 255 & 9927 & 510 \\
\bottomrule
\end{tabular*}
\endgroup
\end{table}

\paragraph{Comparison using standard COD training sources.}
To align the COD-specific training sources with those
commonly used by dedicated COD networks, we train a
CamoPoint variant using only CAMO-Train and COD10K-Train.
We retain the corresponding source subsets and seed-42
splits in \Cref{tab:data}, yielding 2,805 training and
129 validation examples for SFT, and 3,590 training and
169 validation examples for both RL stages.
The SFT subset follows the same generated-mask IoU
threshold of 0.7.
Starting from Qwen3-VL-8B-Instruct, we train SFT,
discovery RL, and inspection RL for three epochs each,
while keeping SAM2 frozen.
We evaluate the final discovery and inspection
checkpoints on CAMO, COD10K, and NC4K.
No examples from ACOD-12K, ACOD2K, or PlantCamo
are used in this variant's COD-specific training. 

\Cref{tab:standard-cod-training} compares this variant
with all baselines in the main comparison table.
Among the MLLM--SAM methods, CamoPoint achieves the best
results across all four metrics on COD10K and the highest
weighted F-measure on NC4K. Its weighted F-measure also exceeds all listed dedicated
COD networks on COD10K.
Inspection improves all four metrics over discovery
on all three benchmarks, showing that its benefits
persist when COD-specific training is restricted
to CAMO and COD10K.

\begin{table*}[!t]
\centering
\begingroup
\supptab{A}{2}
\caption{Comparison with the main-table baselines using CamoPoint
trained only on the filtered CAMO and COD10K subsets described
in \Cref{app:data}. Baseline results are reproduced from the
main comparison table. COD training indicates task-specific
training on COD data. D denotes discovery, and D+I adds one
inspection--correction step. Within the MLLM--SAM group,
bold marks the best values and underlining marks the
second- and third-best values.}
\label{tab:standard-cod-training}

\footnotesize
\setlength{\tabcolsep}{1.8pt}
\renewcommand{\arraystretch}{1.08}

\begin{tabularx}{\textwidth}
{@{}lccc*{12}{>{\centering\arraybackslash}X}@{}}
\toprule
\multirow{2}{*}{\shortstack[l]{Method\\(Params.)}}
& \multirow{2}{*}{Year}
& \multirow{2}{*}{\shortstack{COD\\Training}}
& \multirow{2}{*}{Stage}
& \multicolumn{4}{c}{NC4K}
& \multicolumn{4}{c}{COD10K}
& \multicolumn{4}{c}{CAMO}\\
\cmidrule(lr){5-8}
\cmidrule(lr){9-12}
\cmidrule(lr){13-16}
& & &
& $S_\alpha\uparrow$ & $F_\beta^w\uparrow$
& $E_\phi\uparrow$ & $\mathcal{M}\downarrow$
& $S_\alpha\uparrow$ & $F_\beta^w\uparrow$
& $E_\phi\uparrow$ & $\mathcal{M}\downarrow$
& $S_\alpha\uparrow$ & $F_\beta^w\uparrow$
& $E_\phi\uparrow$ & $\mathcal{M}\downarrow$\\
\midrule
\multicolumn{16}{@{}l}{\textbf{Dedicated COD networks}}\\
\addlinespace[2pt]

DGNet~\cite{ji2023dgnet}
& 2023 & Yes & --
& .857 & .784 & .911 & .042
& .822 & .693 & .896 & .033
& .839 & .769 & .901 & .057\\

FDNet~\cite{song2023fdnet}
& 2023 & Yes & --
& .865 & .803 & .911 & .042
& .857 & .763 & .918 & .028
& .836 & .777 & .886 & .066\\

FSANet~\cite{zhang2024fsanet}
& 2024 & Yes & --
& .846 & .773 & .899 & .047
& .822 & .699 & .890 & .034
& .821 & .752 & .883 & .068\\

MDSAM~\cite{gao2024mdsam}
& 2024 & Yes & --
& .875 & -- & .921 & .037
& .862 & -- & .921 & .025
& .852 & -- & .903 & .053\\

ZoomNeXt~\cite{pang2024zoomnext}
& 2024 & Yes & --
& .903 & .863 & .951 & .028
& .898 & .827 & .956 & .018
& .889 & .857 & .945 & .041\\

SPANet~\cite{zhang2024spanet}
& 2024 & Yes & --
& .849 & .788 & .906 & .045
& .835 & .727 & .905 & .031
& .822 & .772 & .883 & .070\\

EPFDNet~\cite{fang2025epfdnet}
& 2025 & Yes & --
& .844 & .780 & .906 & .044
& .815 & .700 & .894 & .033
& .817 & .757 & .886 & .068\\

LiteCOD~\cite{khan2025litecod}
& 2025 & Yes & --
& .870 & .822 & -- & .036
& .852 & .765 & -- & .026
& .841 & .796 & -- & .056\\

SENet~\cite{hao2025senet}
& 2025 & Yes & --
& .889 & .843 & .933 & .032
& .865 & .780 & .925 & .024
& .888 & .847 & .932 & .039\\

IP-SAM~\cite{zhang2026ipsam}
& 2026 & Yes & --
& .911 & .873 & .943 & .026
& .906 & .838 & .947 & .017
& .912 & .878 & .946 & .032\\

\midrule
\multicolumn{16}{@{}l}{\textbf{MLLM--SAM pipeline}}\\
\addlinespace[2pt]

\multirow[c]{2}{*}{%
  \shortstack[l]{%
    InternVL3.5-8B~\cite{internvl352025}\\
    {\scriptsize (8B)}%
  }%
}
& \multirow[c]{2}{*}{2025}
& \multirow[c]{2}{*}{No}
& D
& .783 & .718 & .845 & .089
& .736 & .628 & .805 & .105
& .708 & .639 & .760 & .138\\
& & & D+I
& .789 & .723 & .848 & .086
& .736 & .621 & .797 & .106
& .724 & .652 & .784 & .127\\
\addlinespace[2pt]

\multirow[c]{2}{*}{%
  \shortstack[l]{%
    Qwen3-VL-8B-Instruct~\cite{bai2025qwen3vl}\\
    {\scriptsize (8B)}%
  }%
}
& \multirow[c]{2}{*}{2025}
& \multirow[c]{2}{*}{No}
& D
& .854 & .827 & .906 & .050
& .853 & .807 & .911 & .039
& .786 & .748 & .831 & .087\\
& & & D+I
& .856 & .823 & .909 & .049
& .856 & .804 & .916 & .036
& .793 & .760 & .847 & .089\\
\addlinespace[2pt]

\multirow[c]{2}{*}{%
  \shortstack[l]{%
    MiMo-V2.6-Flash~\cite{xiaomi2026mimov26flash}\\
    {\scriptsize (309B)}%
  }%
}
& \multirow[c]{2}{*}{2026}
& \multirow[c]{2}{*}{No}
& D
& .842 & .797 & .893 & .057
& .822 & .742 & .876 & .055
& .791 & .756 & .842 & .089\\
& & & D+I
& .852 & .810 & .900 & .054
& .829 & .752 & .880 & .054
& .808 & .776 & .857 & .084\\
\addlinespace[2pt]

\multirow[c]{2}{*}{%
  \shortstack[l]{%
    GLM-5.3-Flash~\cite{zai2026glm53flash}\\
    {\scriptsize (320B)}%
  }%
}
& \multirow[c]{2}{*}{2026}
& \multirow[c]{2}{*}{No}
& D
& \underline{.885} & \underline{.869}
& \underline{.935} & \underline{.034}
& .884 & \underline{.854}
& \underline{.942} & \underline{.024}
& .831 & .808 & .881 & \underline{.064}\\
& & & D+I
& \textbf{.889} & \underline{.869}
& \textbf{.939} & \textbf{.033}
& \underline{.886} & .848
& \underline{.941} & \underline{.025}
& \textbf{.848} & \textbf{.828}
& \textbf{.901} & \textbf{.057}\\
\addlinespace[2pt]

\multirow[c]{2}{*}{%
  \shortstack[l]{%
    DeepSeek-V4.1-Flash~\cite{deepseek2026v41flash}\\
    {\scriptsize (552B)}%
  }%
}
& \multirow[c]{2}{*}{2026}
& \multirow[c]{2}{*}{No}
& D
& .874 & .854 & .924 & .039
& .867 & .825 & .925 & .031
& .831 & \underline{.812} & .886 & \underline{.063}\\
& & & D+I
& \underline{.884} & .864 & .932 & \underline{.035}
& .876 & .835 & .930 & .029
& \underline{.846} & \textbf{.828}
& \underline{.900} & \textbf{.057}\\
\addlinespace[2pt]

Seg-R1-7B~\cite{you2025segr1}
& 2025 & Yes & --
& .872 & .832 & .916 & .047
& .873 & .820 & .926 & .031
& .826 & .788 & .881 & .073\\

\midrule
\multirow[c]{2}{*}{%
  \shortstack[l]{%
    \textbf{CamoPoint}\\
    {\scriptsize (8B)}%
  }%
}
& \multirow[c]{2}{*}{--}
& \multirow[c]{2}{*}{Yes}
& D
& \underline{.884} & \underline{.866} & .932 & .036
& \underline{.885} & \underline{.853}
& \underline{.941} & \underline{.025}
& .826 & .808 & .878 & .073\\
& & & D+I
& \textbf{.889} & \textbf{.870}
& \underline{.938} & \textbf{.033}
& \textbf{.891} & \textbf{.858}
& \textbf{.946} & \textbf{.023}
& \underline{.839} & \underline{.820}
& \underline{.898} & .067\\

\bottomrule
\end{tabularx}
\endgroup
\end{table*}

\section{Additional Results and Qualitative Analysis}
\label{app:qualitative}

\subsection{Transfer to SOD}
\label{app:sod-cases}
\paragraph{Dataset and evaluation settings.}
ECSSD~\cite{yan2013ecssd} is a salient object detection dataset containing 1,000 natural images with manually annotated salient-object masks and structurally complex foregrounds or backgrounds. We evaluate all 1,000 images using the COD-trained checkpoints and frozen SAM2, changing only the prompt from COD to SOD without additional training. We report discovery-only predictions (D) and predictions after one inspection--correction step (D+I).

\paragraph{Qualitative comparison.}

\Cref{fig:sod-qualitative} complements the quantitative SOD
transfer results. We compare CamoPoint with MENet, a dedicated
SOD network, and the Qwen3-VL-8B-Instruct and DeepSeek MLLM--SAM pipelines
on five selected ECSSD images. 

These examples span people and everyday objects of varied sizes
and structures. They illustrate foreground completeness,
background suppression, and preservation of small parts.
CamoPoint closely follows the annotated salient regions in these
cases.

\subsection{Transfer to Visible--Infrared COD}
\label{app:viac}
\paragraph{Dataset and evaluation settings.}
VIAC-test~\cite{liu2026viac} contains 300 visible--infrared image pairs with pixel-wise segmentation masks. It captures outdoor artificial camouflage involving vegetation-covered vehicles, camouflage nets, and camouflage suits. We evaluate on the 300 test pairs of VIAC~\cite{liu2026viac}
using RGB, infrared (IR), and paired RGB+IR inputs, without
VIAC-specific training. Single-modality discovery receives
one image, and inspection receives that image together with
its predicted-mask overlay. With paired inputs, discovery
receives the aligned RGB and IR images, while inspection
receives both images and the corresponding overlays of the
same current mask. SAM2 operates on the RGB image in the
paired setting.

\begin{table}[!htbp]
\centering
\captionsetup{hypcap=false}
\supptab{B}{1}
\caption{Complete results on VIAC. The MLLM--SAM pipelines are evaluated without VIAC-specific training. D denotes discovery and D+I adds one inspection--correction step. $E_\phi^a$ denotes adaptive E-measure.}
\label{tab:viac-full}
\vspace{5pt}
\begingroup
\footnotesize
\setlength{\tabcolsep}{1.8pt}
\renewcommand{\arraystretch}{1.02}
\begin{tabular*}{\columnwidth}{@{\extracolsep{\fill}}lc*{4}{c}@{}}
\toprule
Method & Stage & $S_\alpha\!\uparrow$ & $F_\beta^w\!\uparrow$ & $E_\phi^a\!\uparrow$ & MAE$\!\downarrow$\\
\midrule
\multicolumn{6}{@{}l}{\textbf{Methods trained on VIAC (Full fine-tuning)}}\\
\addlinespace[2pt]
HitNet~\cite{hu2023hitnet} & -- & .930 & .920 & .982 & .011 \\
SPNet~\cite{zhang2023spnet} & -- & .929 & .923 & .980 & .011 \\
CGFINet~\cite{liu2026viac} & -- & .932 & .925 & .986 & .011 \\
\midrule
\multicolumn{6}{@{}l}{\textbf{MLLM--SAM pipelines (Zero-shot): RGB input}}\\
\addlinespace[2pt]
InternVL3.5-8B~\cite{internvl352025} & D & .656 & .579 & .733 & .184\\
 & D+I & .664 & .593 & .747 & .184\\
Qwen3-VL-8B-Instruct~\cite{bai2025qwen3vl}& D & .770 & .752 & .824 & .113 \\
 & D+I & .800 & .772 & .861 & .082 \\
\textbf{CamoPoint} & D & .843 & .821 & .889 & .043 \\
 & D+I & .854 & .835 & .901 & .037 \\
\midrule
\multicolumn{6}{@{}l}{\textbf{MLLM--SAM pipelines (Zero-shot): IR input}}\\
\addlinespace[2pt]
InternVL3.5-8B~\cite{internvl352025} & D & .580 & .468 & .676 & .209\\
 & D+I & .589 & .472 & .685 & .202\\
Qwen3-VL-8B-Instruct~\cite{bai2025qwen3vl} & D & .623 & .574 & .722 & .219 \\
 & D+I & .650 & .590 & .744 & .190 \\
\textbf{CamoPoint} & D & .743 & .663 & .845 & .074 \\
 & D+I & .754 & .676 & .861 & .068 \\
\midrule
\multicolumn{6}{@{}l}{\textbf{MLLM--SAM pipelines (Zero-shot): RGB+IR inputs}}\\
\addlinespace[2pt]
InternVL3.5-8B~\cite{internvl352025} & D & .600 & .509 & .664 & .213\\
 & D+I & .612 & .516 & .697 & .208\\
Qwen3-VL-8B-Instruct~\cite{bai2025qwen3vl} & D & .786 & .753 & .834 & .080 \\
 & D+I & .795 & .756 & .852 & .073 \\
\textbf{CamoPoint} & D & .847 & .825 & .895 & .037 \\
 & D+I & .853 & .832 & .902 & .034 \\
\bottomrule
\end{tabular*}
\endgroup

\end{table}

\paragraph{Complete results.}
\Cref{tab:viac-full} reports all three input settings and
includes VIAC-trained networks for reference. CamoPoint
outperforms Qwen3-VL-8B-Instruct and InternVL3.5-8B across all four
metrics at both stages in each input setting. Inspection
further improves all four metrics for CamoPoint under RGB,
IR, and paired inputs, demonstrating transfer of the learned
corrective prompting policy to VIAC.

\begin{figure*}[!b]
\centering
\noindent
\begin{minipage}{\textwidth}
\centering
\captionsetup{hypcap=false,skip=4pt}
\includegraphics[width=1\textwidth]{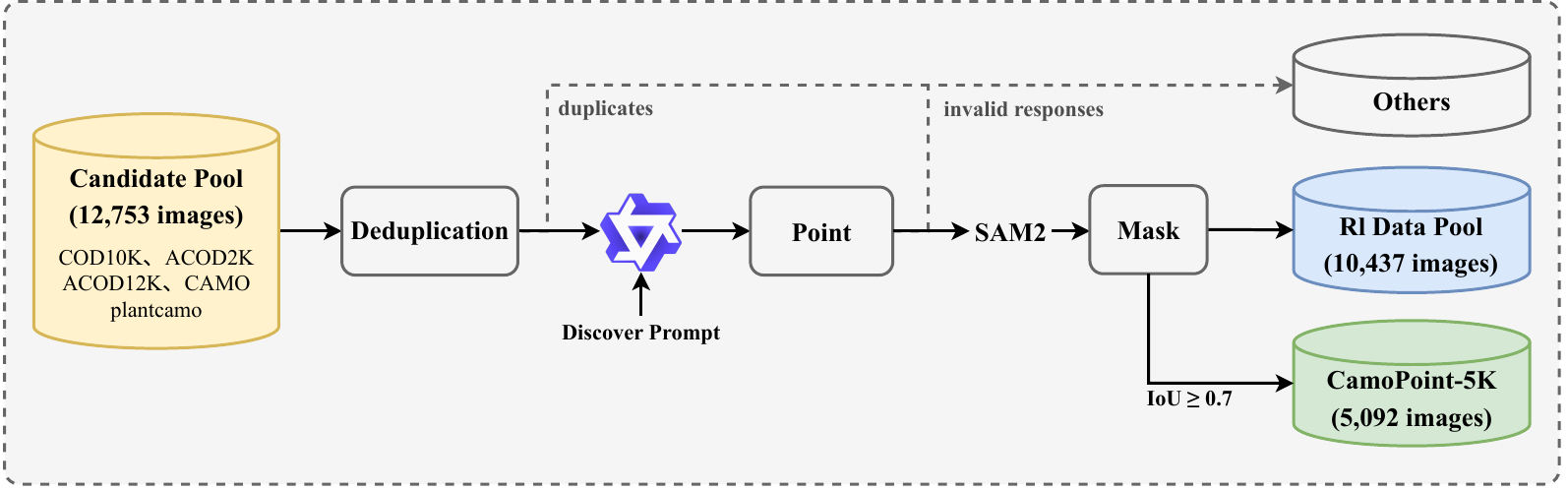}
\suppfig{A}{1}
\captionof{figure}{Data construction from COD10K, ACOD2K,
ACOD-12K, CAMO, and PlantCamo. }
\label{fig:data-construction-pipeline}
\end{minipage}
\par\addvspace{6pt}
\noindent
\begin{minipage}{\textwidth}
\centering
\captionsetup{hypcap=false,skip=4pt}
\includegraphics[
    width=1\textwidth
]{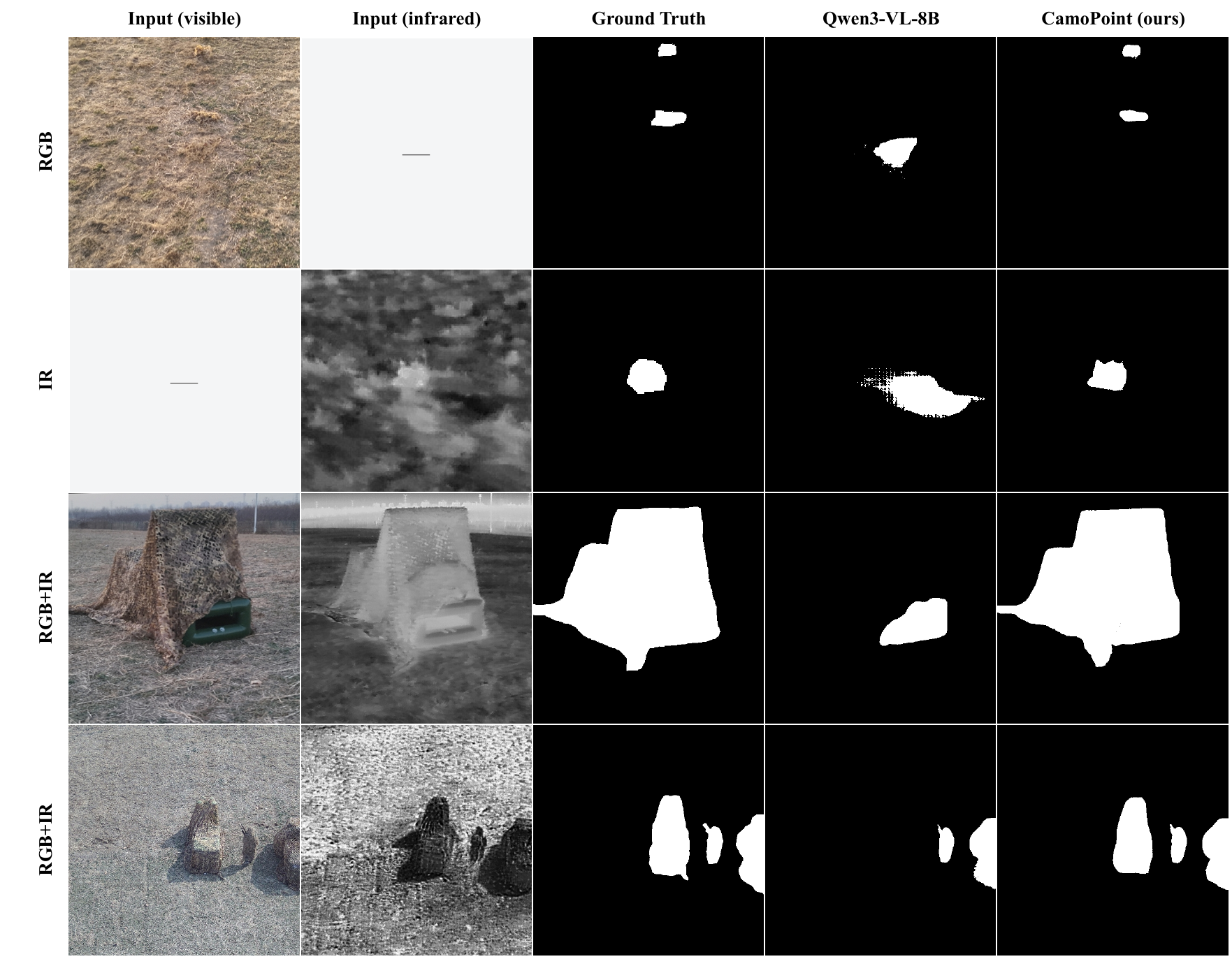}
\suppfig{B}{1}
\captionof{figure}{Qualitative comparison on four VIAC test images.
Rows 1 and 2 use RGB-only and IR-only inputs, respectively;
rows 3--4 use paired RGB+IR inputs.
Columns show the visible image, infrared image, ground truth,
Qwen3-VL-8B-Instruct, and CamoPoint.
A dash indicates an input modality not provided to the model.
All predictions use one inspection--correction step (D+I),
without VIAC-specific training.}
\label{fig:viac-qualitative}
\end{minipage}

\end{figure*}

\paragraph{Qualitative comparison.}
\Cref{fig:viac-qualitative} compares CamoPoint with
the unadapted Qwen3-VL-8B-Instruct baseline under RGB-only, IR-only,
and paired RGB+IR inputs.
In the single-modality examples, CamoPoint better localizes
the annotated foreground and suppresses background responses.
In the paired-input examples, it recovers foreground regions
omitted by the baseline, including the large covered structure
in row 3 and the leftmost target in row 4.

\subsection{Qualitative Analysis of Inspection Behavior}
\label{app:inspection-behavior}

\Cref{fig:inspection-behavior-cases} compares inspection
using CamoPoint-Discovery and CamoPoint-Inspection on four
CAMO images. Both models inspect the same image and
Discovery mask, and their outputs are applied independently
to the same initial segmentation state.

In the first two examples, CamoPoint-Discovery chooses STOP
and retains the initial mask, whereas CamoPoint-Inspection
generates corrective points that remove false foreground
or recover missed foreground. In the last two examples,
both models choose CORRECT, but only CamoPoint-Inspection
places points in polarity-matched error regions.
CamoPoint-Inspection achieves higher final $S_\alpha$
in all four examples, illustrating the differences in
inspection decisions and error-region targeting.

\subsection{Correction on Difficult Images}
\label{app:hard-cases}

\Cref{fig:hard-cases} complements Figure~4 of the main paper.
All examples belong to the same hard subsets: 50 CAMO and
824 NC4K images, corresponding to the lowest-performing 20\%
of each original test set. Selection uses the
average per-image binary-IoU rank across the five unadapted
MLLM--SAM baselines. Inspect recovers missed regions in
rows 1--3 and removes false foreground in rows 4--5.

\subsection{Correction in Multi-Object Scenes}
\label{app:instance-cases}

\Cref{fig:instance-cases} complements Figure~5 of the main paper.
The five images contain 4, 3, 6, 2, and 2 objects, respectively,
according to the ground-truth instance annotations. These examples show inspection recovering missed foreground and removing false foreground in multi-object scenes.

\subsection{Progressive Correction with Selected Points}
\label{app:progressive-correction}

\Cref{fig:progressive-correction} shows cumulative replay
of points from one Inspect output on two NC4K images.

\subsection{Failure Cases}
\label{app:failure-cases}

\Cref{fig:failure-cases} shows four failure cases using
the same initial masks for both checkpoints.
In rows 1, 2, and 4, correction introduces false foreground
or removes correctly segmented foreground, reducing $S_\alpha$.
In row 3, CamoPoint-Inspection chooses STOP despite missing
the wings, whereas CamoPoint-Discovery recovers them.
These cases complement the full-test-set correction
statistics in \Cref{tab:correction-outcomes}.

\section{Complete Prompts}
\label{app:prompts}
\Cref{fig:prompt-teacher,fig:prompt-discovery,fig:prompt-inspect}
provide the data-construction, discovery, and inspection prompts, respectively. 
\Cref{fig:prompt-ecssd-discovery,fig:prompt-ecssd-inspection}
provide the discovery and inspection prompts used for ECSSD. \Cref{fig:prompt-viac-discovery,fig:prompt-viac-inspection}
provide the prompts used for paired RGB+IR inputs on VIAC.

\section{Correction Outcomes}
\label{app:correction-outcomes}

\Cref{tab:correction-outcomes} reports changes in
$S_\alpha$ over the full CAMO and NC4K test sets.
CamoPoint-Inspection achieves the highest mean net gain on both datasets. Compared with CamoPoint-Discovery, it improves more images and reduces the mean degradation magnitude. STOP and invalid outputs retain the initial mask
and are counted as unchanged.

\begin{table}[!htbp]
\centering
\begingroup
\supptab{D}{1}
\captionsetup{font=footnotesize,skip=4pt}
\caption{Full-test-set correction outcomes in $S_\alpha$.
Model names denote the checkpoints used for inspection.
Improve, Equal, and Degrade are percentages of all images.
Gain and Drop are the average increase and decrease on improved
and degraded images, respectively; decreases are shown as negative values.
Net is the average net gain across the full test set.
All score differences are multiplied by 100.}
\label{tab:correction-outcomes}

\footnotesize
\setlength{\tabcolsep}{1.5pt}
\renewcommand{\arraystretch}{1.03}
\begin{tabular*}{\columnwidth}
{@{\extracolsep{\fill}}lrrrrrr@{}}
\toprule
Model
& Improve$\uparrow$
& Equal
& Degrade$\downarrow$
& Gain$\uparrow$
& Drop$\uparrow$
& \textbf{Net$\uparrow$}\\
\midrule
\multicolumn{7}{c}{CAMO (250)}\\
\midrule
SAM2 re-invocation
& \textbf{58.40} & 0.00 & 41.60
& +2.28 & \textbf{-0.79} & +1.00\\
CamoPoint-Discovery
& 47.60 & 16.00 & \textbf{36.40}
& +3.71 & -2.07 & +1.01\\
CamoPoint-Inspection
& 57.20 & 3.20 & 39.60
& \textbf{+3.95} & -1.57 & \textbf{+1.64}\\
\midrule
\multicolumn{7}{c}{NC4K (4,121)}\\
\midrule
SAM2 re-invocation
& 55.74 & 0.00 & 44.26
& +1.54 & \textbf{-0.79} & +0.51\\
CamoPoint-Discovery
& 47.37 & 15.29 & \textbf{37.35}
& +2.15 & -1.40 & +0.49\\
CamoPoint-Inspection
& \textbf{56.52} & 2.94 & 40.55
& \textbf{+2.16} & -1.35 & \textbf{+0.68}\\
\bottomrule
\end{tabular*}
\endgroup
\end{table}

\section{Implementation and Evaluation Details}
\subsection{Training Configuration}
\Cref{tab:training-config} summarizes the training hyperparameters. Both RL stages sample four responses per input with a temperature of 1.0 and a KL coefficient of 0.04.

\begin{table}[!htbp]
\centering
\supptab{E}{1}
\caption{Additional training settings.
Both RL stages use the same settings.}
\label{tab:training-config}
\begingroup
\footnotesize
\setlength{\tabcolsep}{3pt}
\begin{tabular*}{\columnwidth}
{@{\extracolsep{\fill}}lcc@{}}
\toprule
Setting & SFT & Both RL stages \\
\midrule
Batch size per device       & 1  & 1 \\
Gradient accumulation steps & 4  & 8 \\
GRPO responses per input    & -- & 4 \\
KL coefficient              & -- & 0.04 \\
Sampling temperature        & -- & 1.0 \\
Maximum completion tokens   & -- & 1,024 \\
\bottomrule
\end{tabular*}
\endgroup
\end{table}

\subsection{Inference Procedure}

Discovery generates initial point prompts for SAM2. Inspection then receives the original image and its predicted-mask overlay and outputs either STOP or CORRECT. For CORRECT, all newly generated points are appended to the initial points and passed jointly to SAM2, together with the initial low-resolution mask logits of size $256\times256$. The points are applied in a single refinement call. We use greedy decoding and perform one inspection step per image. At both stages, SAM2 produces multiple candidate masks, and we select the candidate with the highest predicted quality score. 

For the inspection controls, behavior analysis, and correction
outcomes in
\Cref{tab:inspection-controls,tab:inspection-behavior,tab:correction-outcomes},
we apply the same parsing rules to both models. A single missing closing JSON brace is repaired in non-truncated responses if the repaired output passes action and point validation. This repair recovers outputs from CamoPoint-Discovery; no outputs from CamoPoint-Inspection require this repair on the evaluated COD test sets. 

CORRECT requires 1--8 distinct points with valid polarities and integer coordinates in $[0, 1000]$; conflicting polarities at the same coordinate are rejected. STOP requires an empty point list. STOP and invalid outputs retain the initial mask, and all test images remain in the segmentation evaluation.

\subsection{Inference Time}
\label{app:inference-time}
We measure average inference time over all 250 CAMO
images on a single NVIDIA RTX 5090 (32\,GB), using
batch size 1 and greedy decoding after 10 warm-up images.
Both stages share a resident backbone with separate
LoRA adapters. Timing excludes model loading, disk I/O,
and metric computation.
Discovery takes 10.62\,s per image, while one inspection
step adds 9.26\,s, resulting in 19.88\,s for the complete
D+I pipeline. MLLM processing and generation dominate
the runtime.

\clearpage
\onecolumn
\raggedbottom
\noindent
\begin{minipage}{\textwidth}
\centering
\captionsetup{hypcap=false}
\includegraphics[width=.94\textwidth,height=.88\textheight,keepaspectratio]{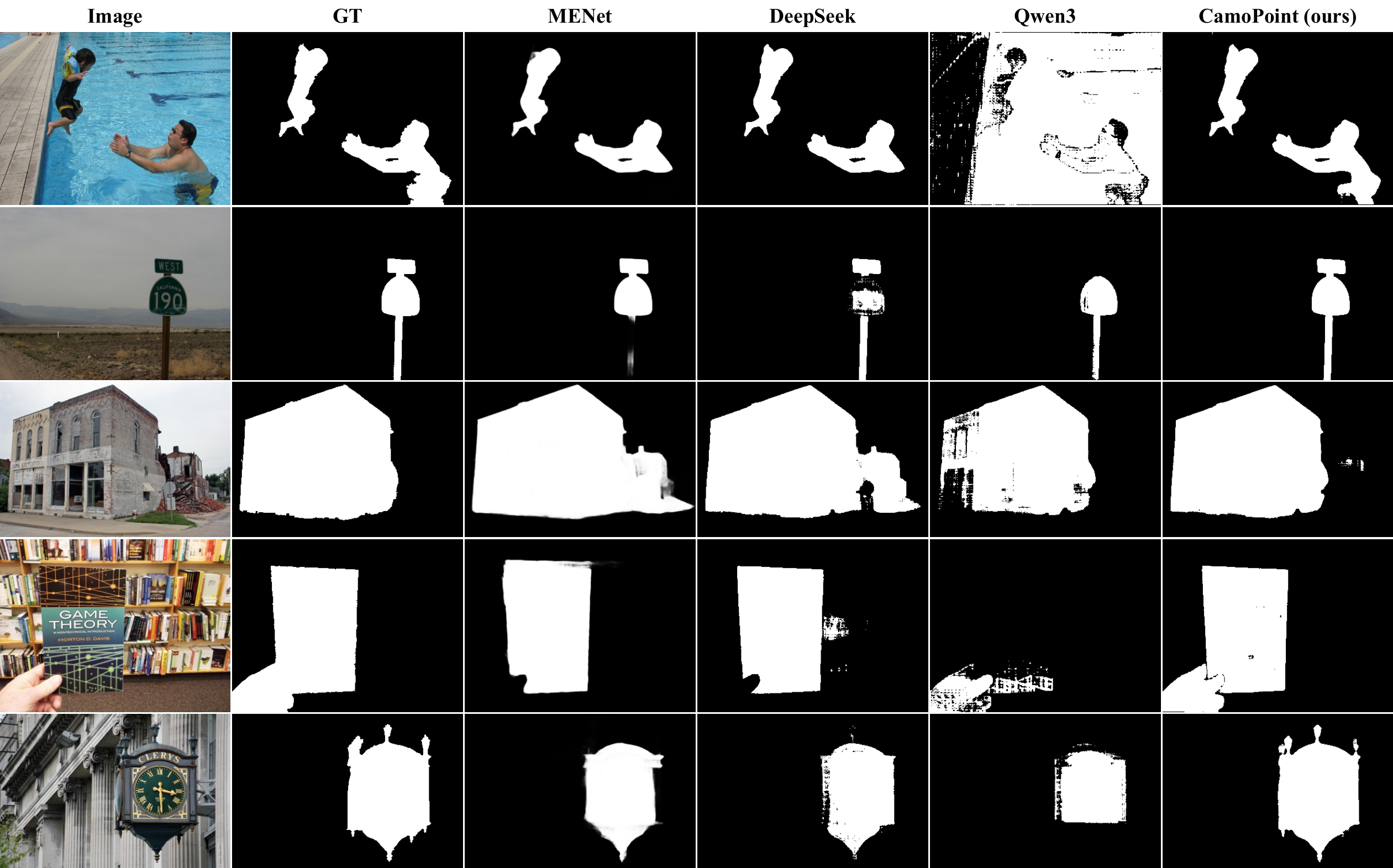}
\suppfig{B}{2}
\captionof{figure}{Qualitative comparison on five ECSSD images.
MENet is a dedicated SOD network; all MLLM--SAM results
are shown at D+I without SOD-specific training.}
\label{fig:sod-qualitative}
\end{minipage}
\par\addvspace{10pt}
\noindent
\begin{minipage}{\textwidth}
\centering
\captionsetup{hypcap=false}
\includegraphics[width=.94\textwidth,height=.88\textheight,keepaspectratio]{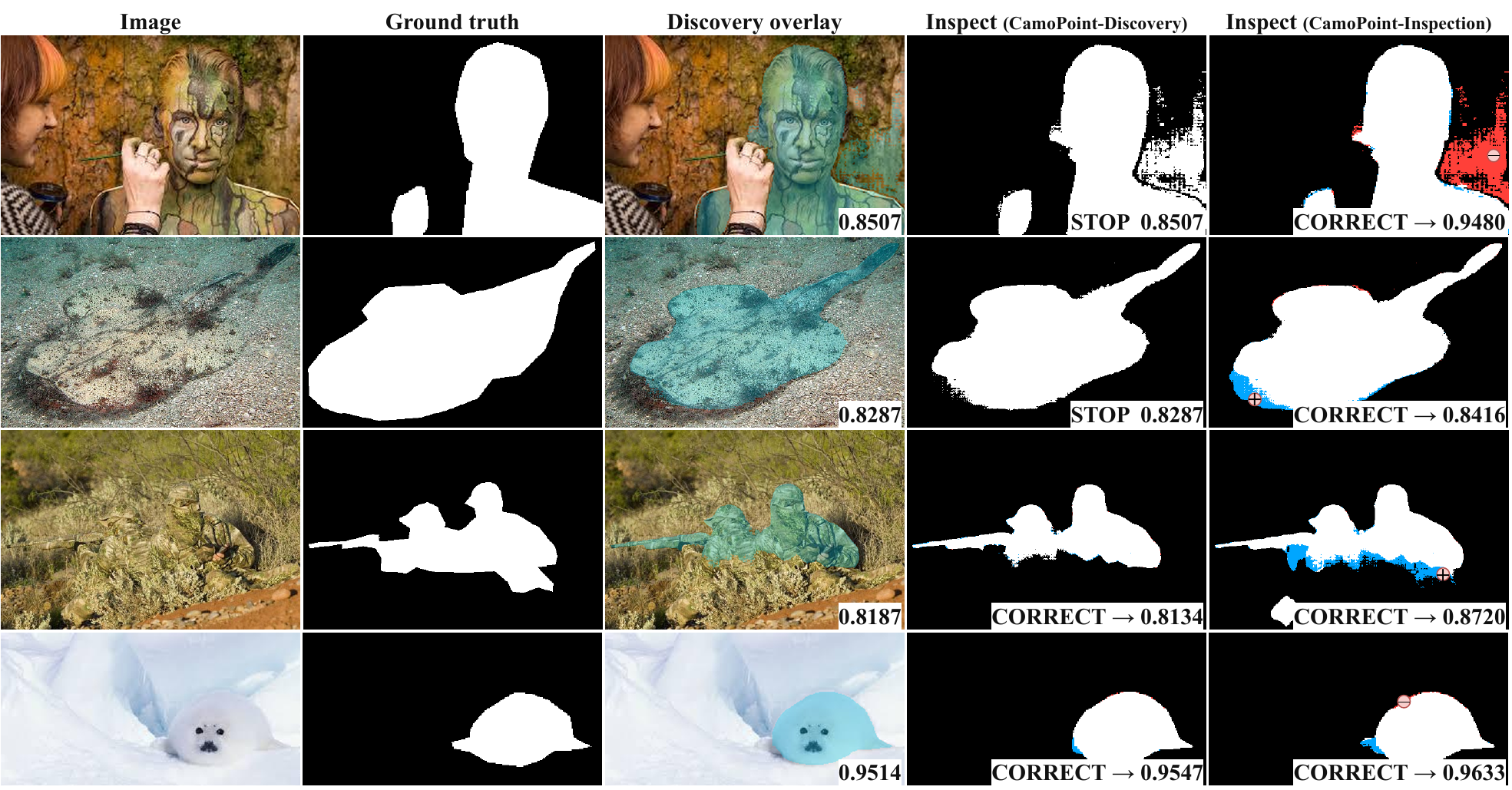}
\suppfig{B}{3}
\captionof{figure}{Inspection behavior on four CAMO images. Columns
show the image, ground truth, Discovery mask overlay, and
inspection results using CamoPoint-Discovery and
CamoPoint-Inspection. Blue and red mark correctly recovered foreground and correctly removed false foreground respectively, relative to Discovery,
using ground truth for visualization. $+$/$-$ denotes
point polarity. Values report $S_\alpha$.}
\label{fig:inspection-behavior-cases}
\end{minipage}

\clearpage
\noindent
\begin{minipage}{\textwidth}
\centering
\captionsetup{hypcap=false,skip=5pt}
\includegraphics[width=.66\textwidth]{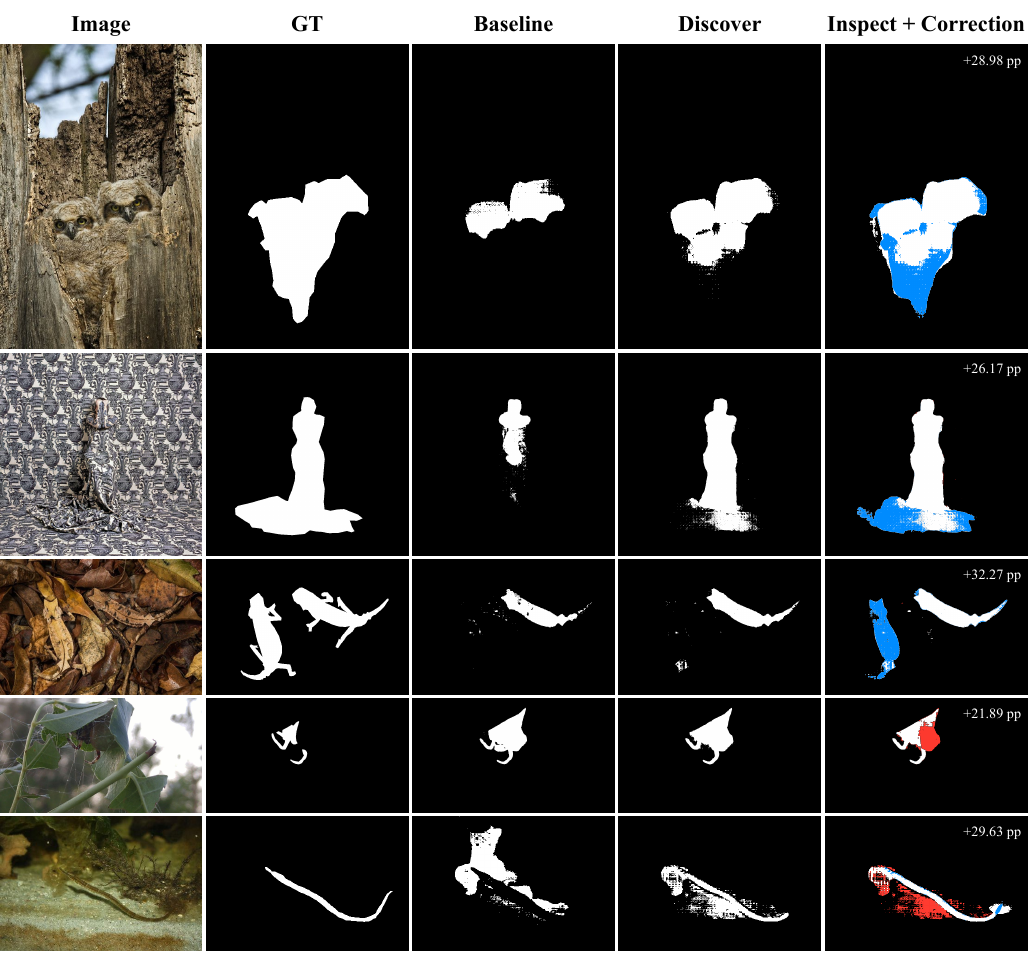}
\suppfig{B}{4}
\captionof{figure}{Correction on difficult images from CAMO
(rows 1--2) and NC4K (rows 3--5). Values report the
per-image binary-IoU gain from inspection in percentage points.
Red and blue highlight successfully removed false foreground and recovered foreground.}
\label{fig:hard-cases}
\end{minipage}
\par\addvspace{12pt}
\noindent
\begin{minipage}{\textwidth}
\centering
\captionsetup{hypcap=false,skip=5pt}
\includegraphics[width=.66\textwidth]{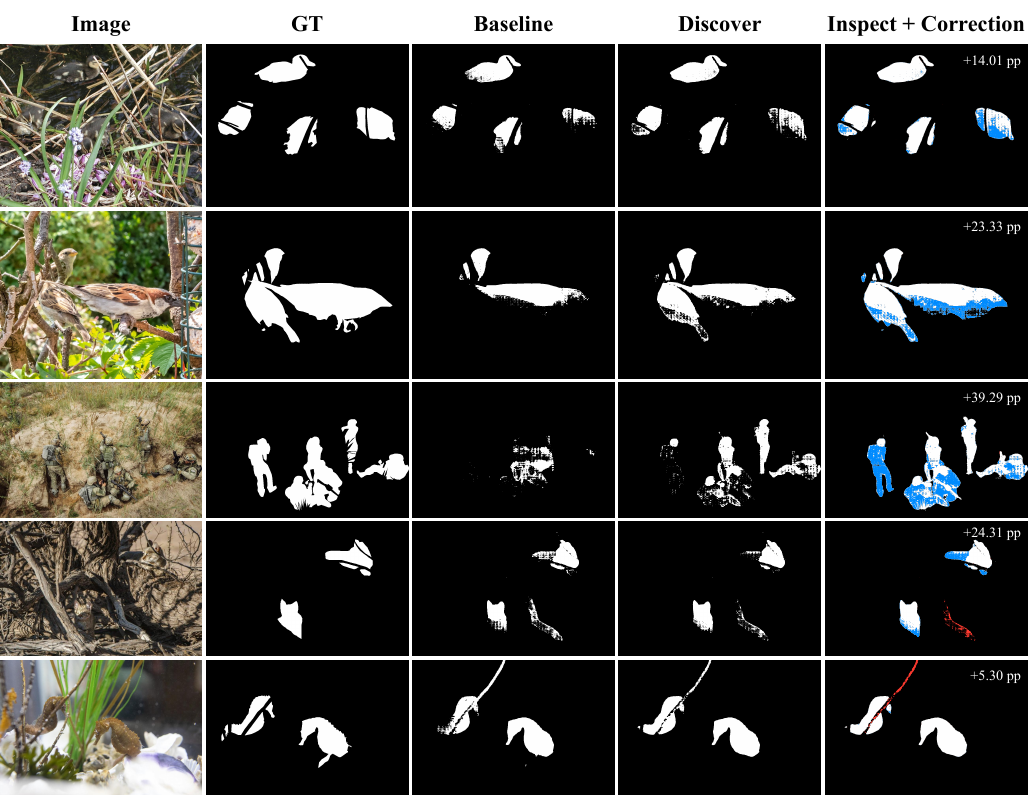}
\suppfig{B}{5}
\captionof{figure}{Multi-object examples from COD10K (rows 1--2)
and NC4K (rows 3--5). Red and blue mark removed false foreground and recovered foreground, respectively.}
\label{fig:instance-cases}
\end{minipage}

\clearpage
\noindent
\begin{minipage}{\textwidth}
\centering
\captionsetup{hypcap=false,skip=5pt}
\includegraphics[width=.88\textwidth]{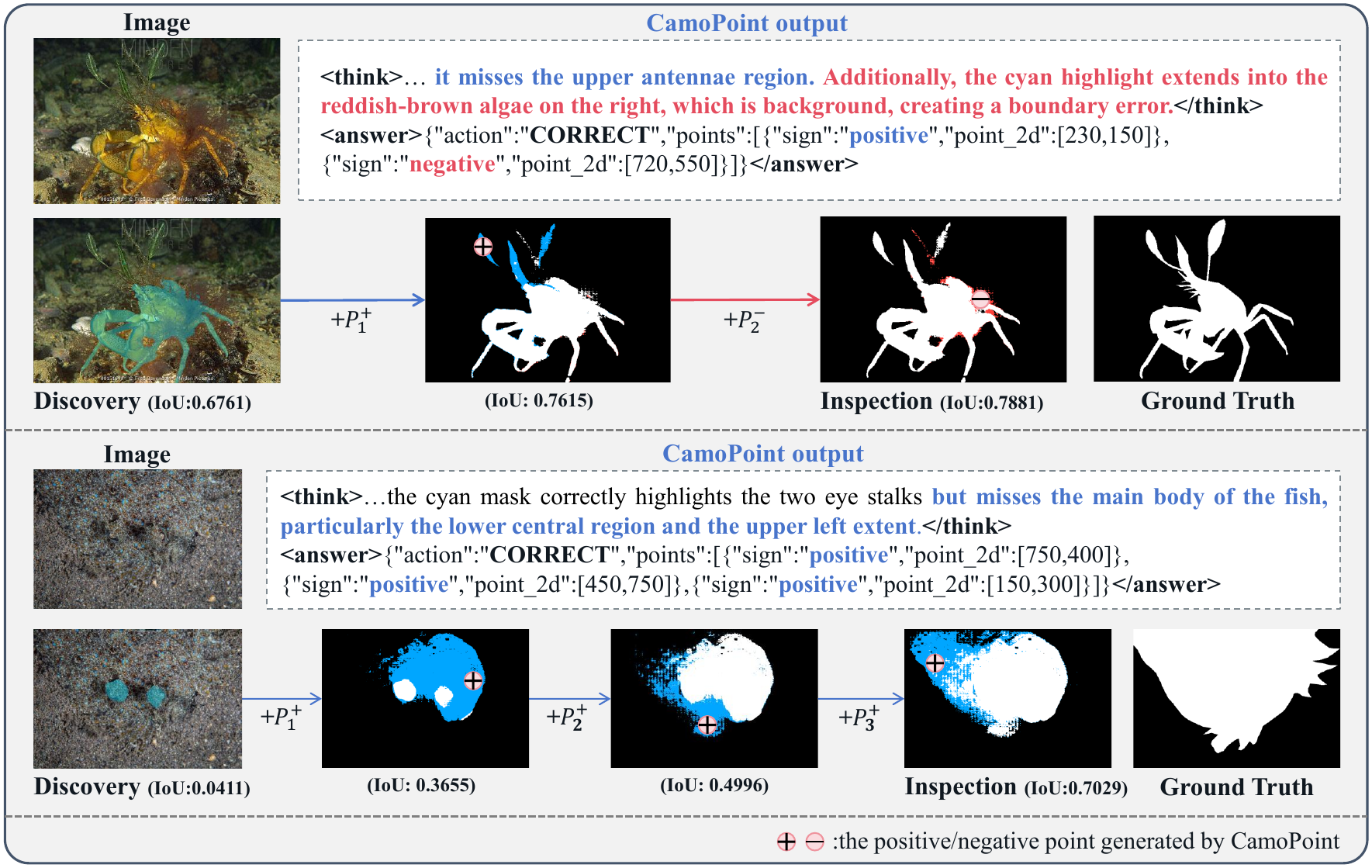}
\suppfig{B}{6}
\captionof{figure}{Progressive correction on NC4K images. Model-output excerpts retain only
selected points, listed in order. Each step cumulatively
adds the indicated point. Blue and red mark correctly recovered foreground and correctly removed false foreground respectively, relative to the preceding
mask, using ground truth for visualization only. IoU values
correspond to these replays.}
\label{fig:progressive-correction}
\end{minipage}
\par\addvspace{12pt}
\noindent
\begin{minipage}{\textwidth}
\centering
\captionsetup{hypcap=false,skip=5pt}
\includegraphics[width=.94\textwidth]{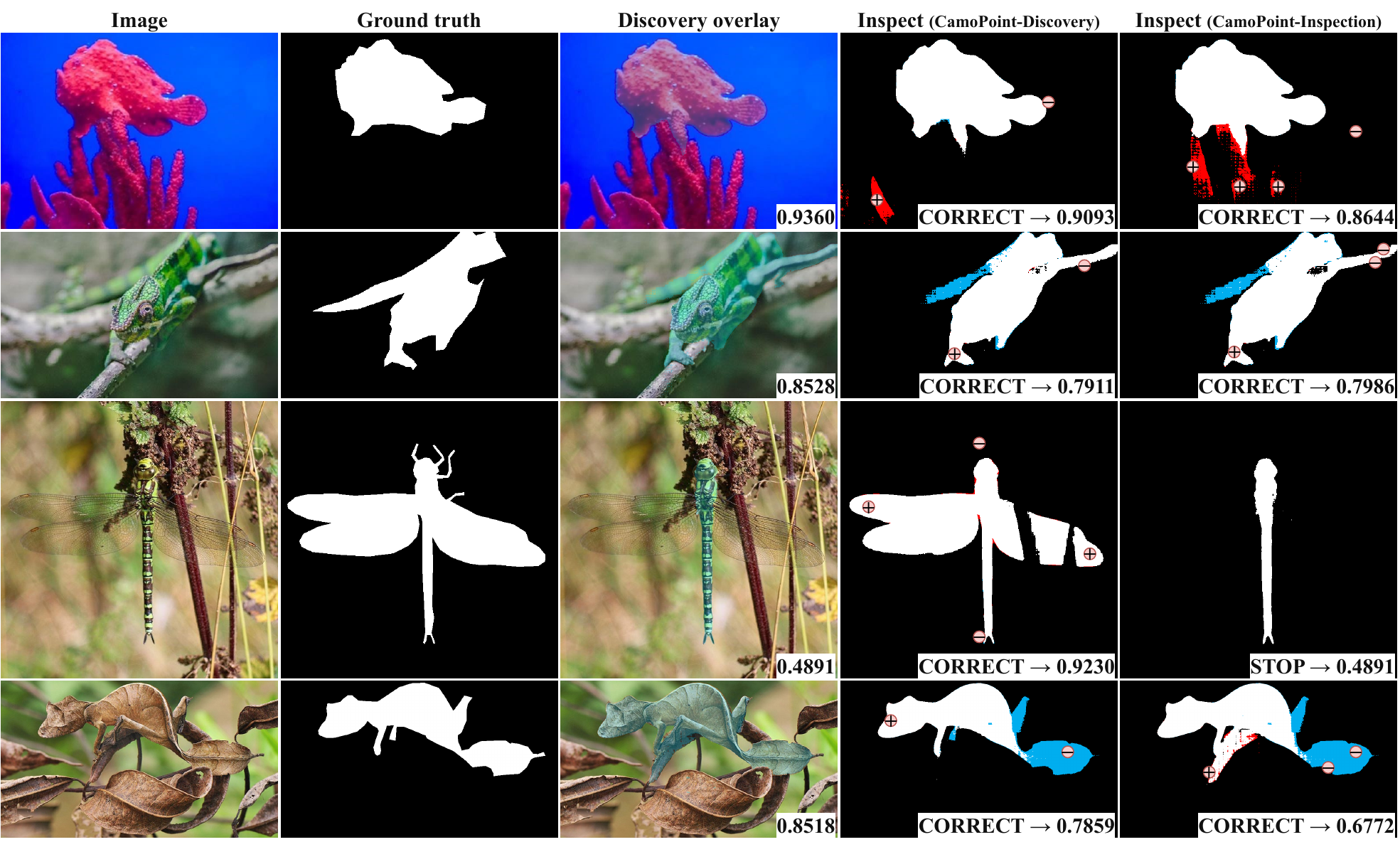}
\suppfig{B}{7}
\captionof{figure}{Failure cases on CAMO and NC4K.
Both checkpoints inspect the same initial masks.
Red and blue indicate newly introduced false positives and false negatives,
respectively, relative to the initial mask.
Values report $S_\alpha$; $+$/$-$ denotes point polarity.}
\label{fig:failure-cases}
\end{minipage}

\clearpage
\noindent
\begin{minipage}{\textwidth}
\centering
\captionsetup{hypcap=false}
\includegraphics[width=\textwidth,height=.88\textheight,keepaspectratio]{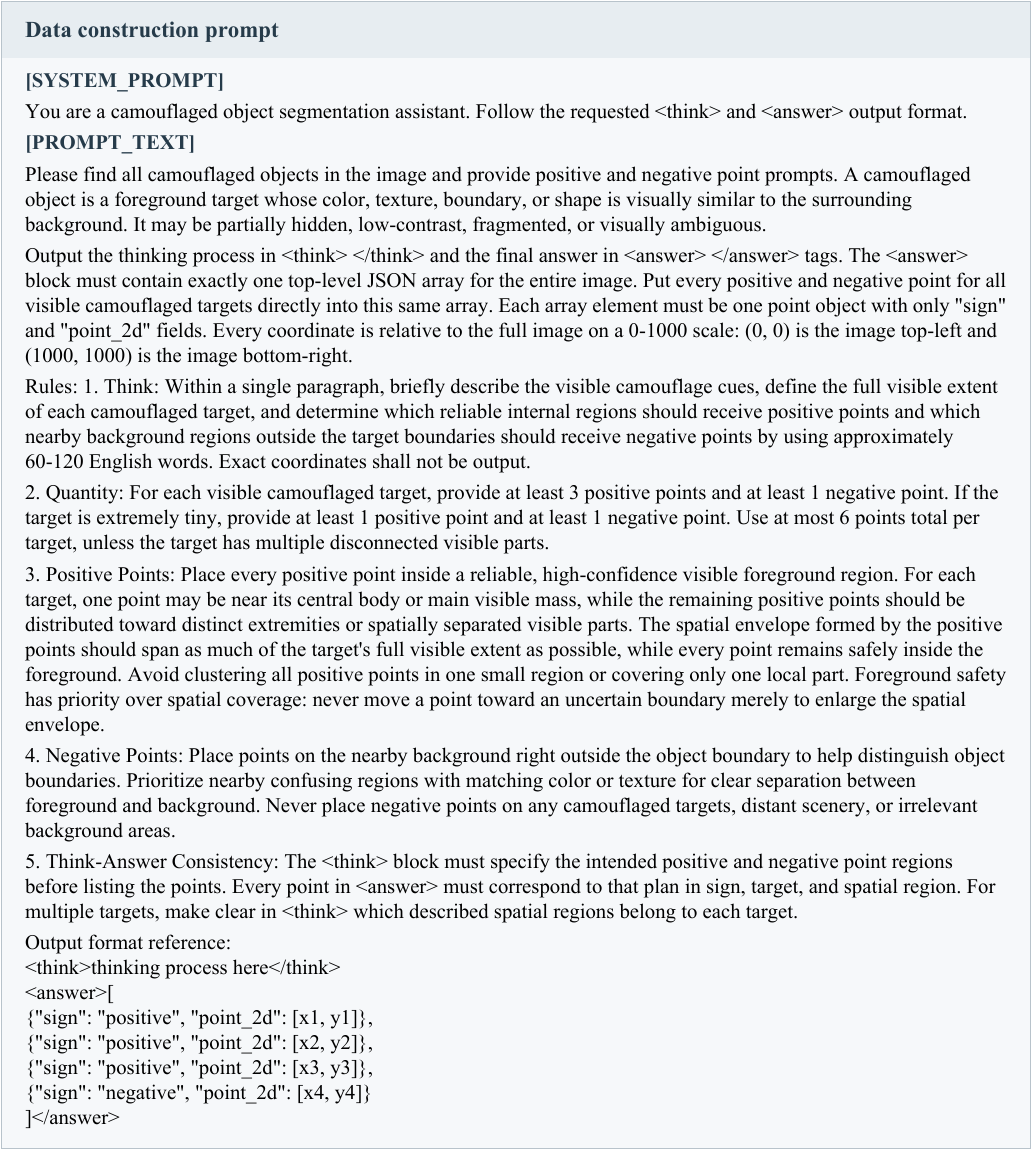}
\suppfig{C}{1}
\captionof{figure}{Complete data-construction prompt used to construct CamoPoint5K.}
\label{fig:prompt-teacher}
\end{minipage}
\clearpage
\noindent
\begin{minipage}{\textwidth}
\centering
\captionsetup{type=figure,hypcap=false,skip=2pt}
\includegraphics[width=\textwidth,height=.88\textheight,keepaspectratio]
  {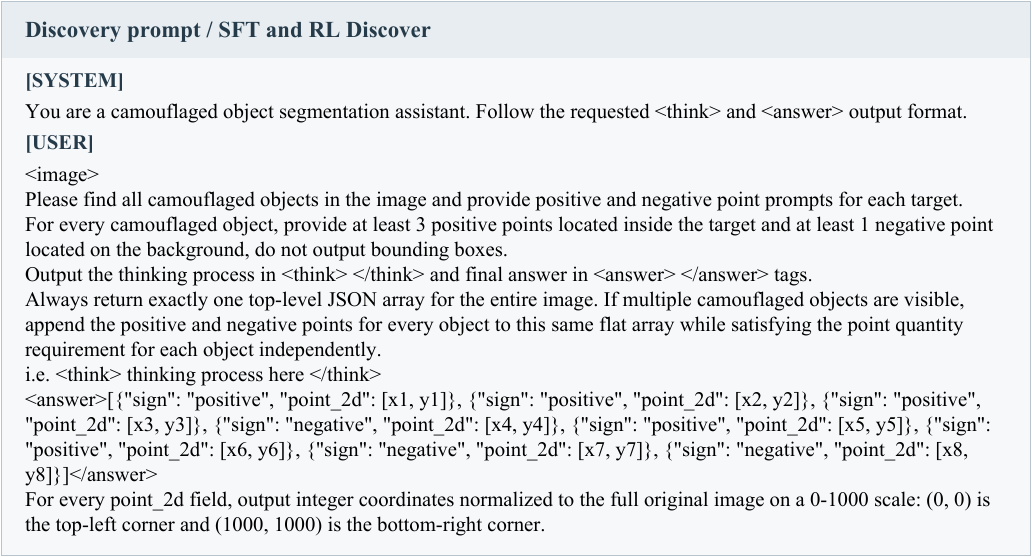}
\suppfig{C}{2}
\caption{Complete discovery prompt used for SFT Discover and RL Discover.}
\label{fig:prompt-discovery}
\end{minipage}

\par\addvspace{10pt} 

\noindent
\begin{minipage}{\textwidth}
\centering
\captionsetup{type=figure,hypcap=false,skip=2pt}
\includegraphics[width=\textwidth,height=.88\textheight,keepaspectratio]
  {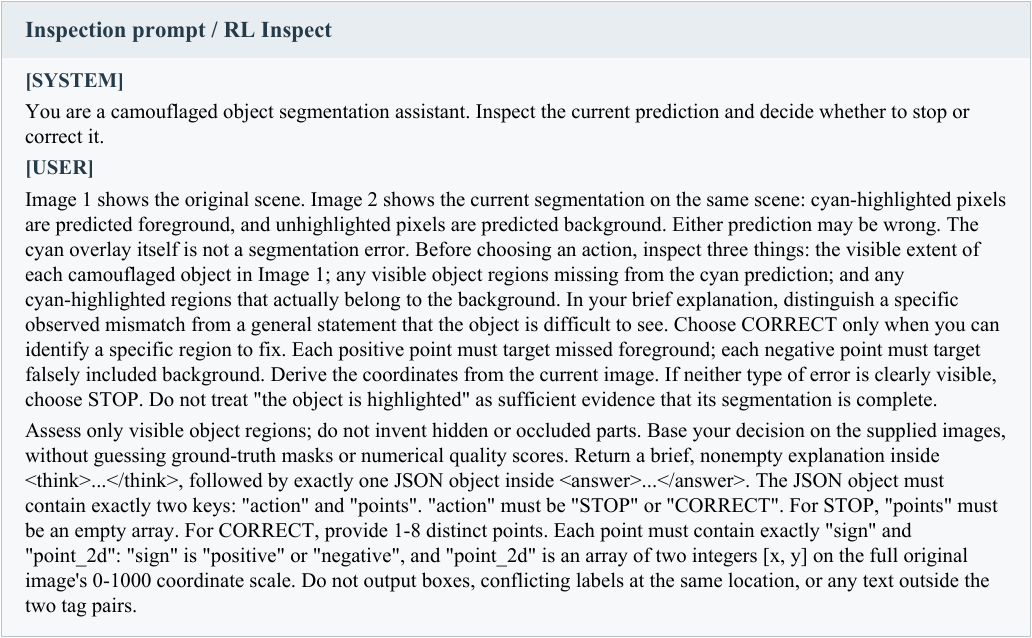}
\suppfig{C}{3}
\caption{Complete inspection prompt used by CamoPoint-Inspection.}
\label{fig:prompt-inspect}
\end{minipage}

\clearpage
\noindent
\begin{minipage}{\textwidth}
\centering
\captionsetup{type=figure,hypcap=false,skip=2pt}
\includegraphics[
    width=\textwidth,
    height=.88\textheight,
    keepaspectratio
]{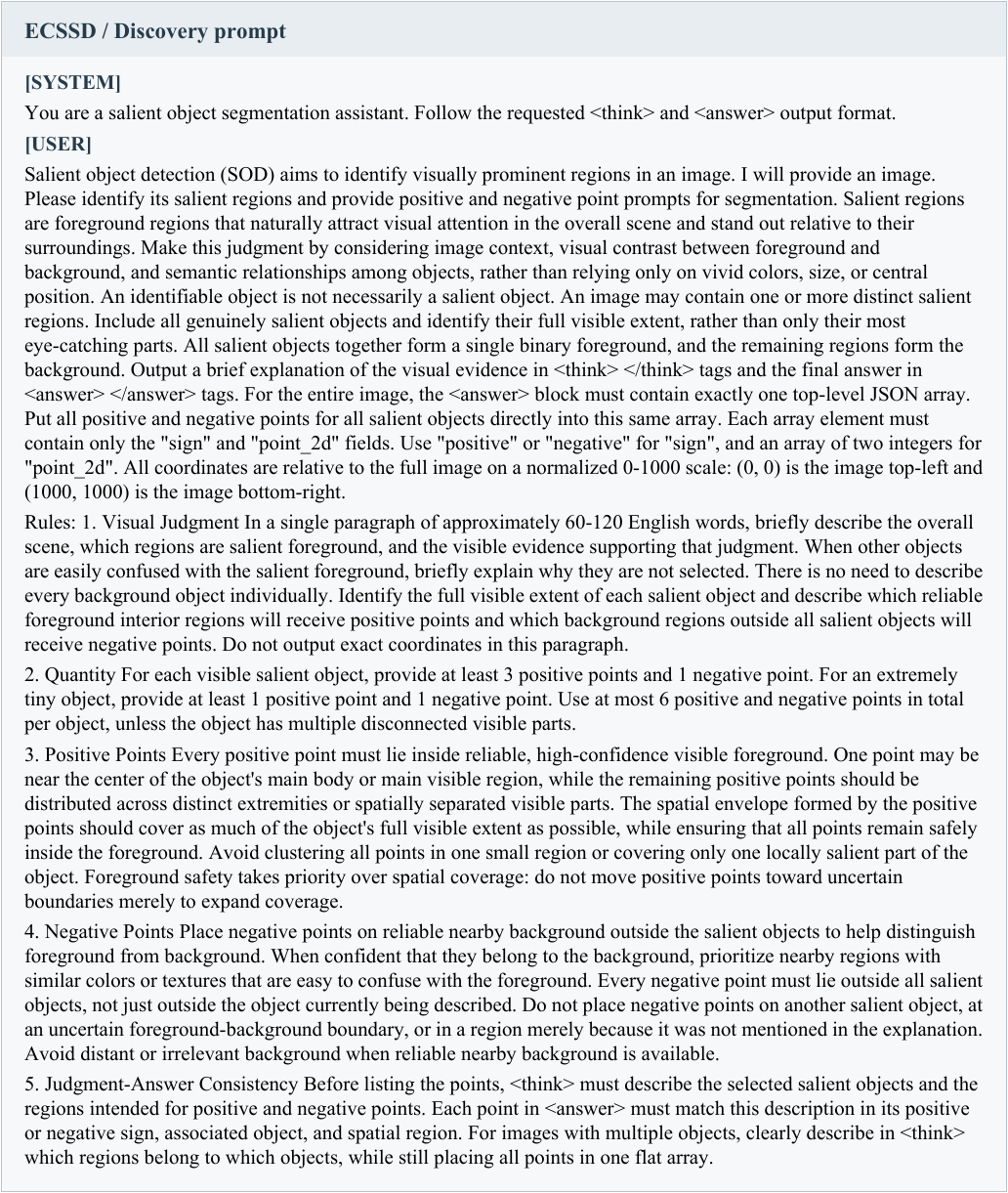}
\suppfig{C}{4}
\caption{Complete discovery prompt used for ECSSD.}
\label{fig:prompt-ecssd-discovery}
\end{minipage}

\clearpage
\noindent
\begin{minipage}{\textwidth}
\centering
\captionsetup{type=figure,hypcap=false,skip=2pt}
\includegraphics[
    width=.94\textwidth,
    height=.88\textheight,
    keepaspectratio
]{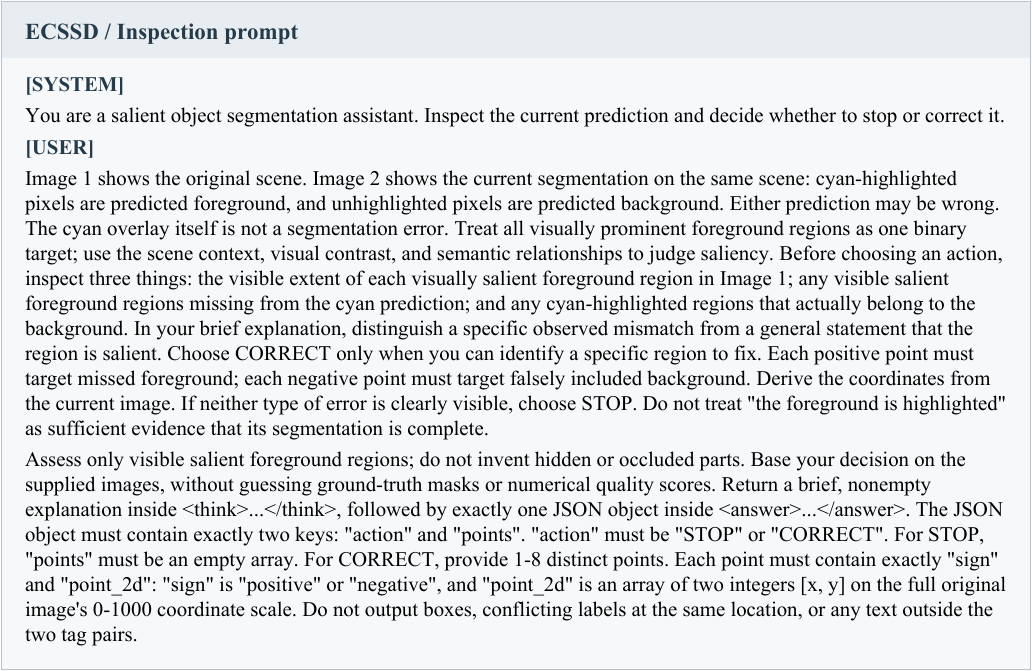}
\suppfig{C}{5}
\caption{Complete inspection prompt used for ECSSD.
Inputs are the image and its mask overlay.}
\label{fig:prompt-ecssd-inspection}
\end{minipage}
\par\addvspace{10pt}
\noindent
\begin{minipage}{\textwidth}
\centering
\captionsetup{type=figure,hypcap=false,skip=2pt}
\includegraphics[
    width=.94\textwidth,
    height=.88\textheight,
    keepaspectratio
]{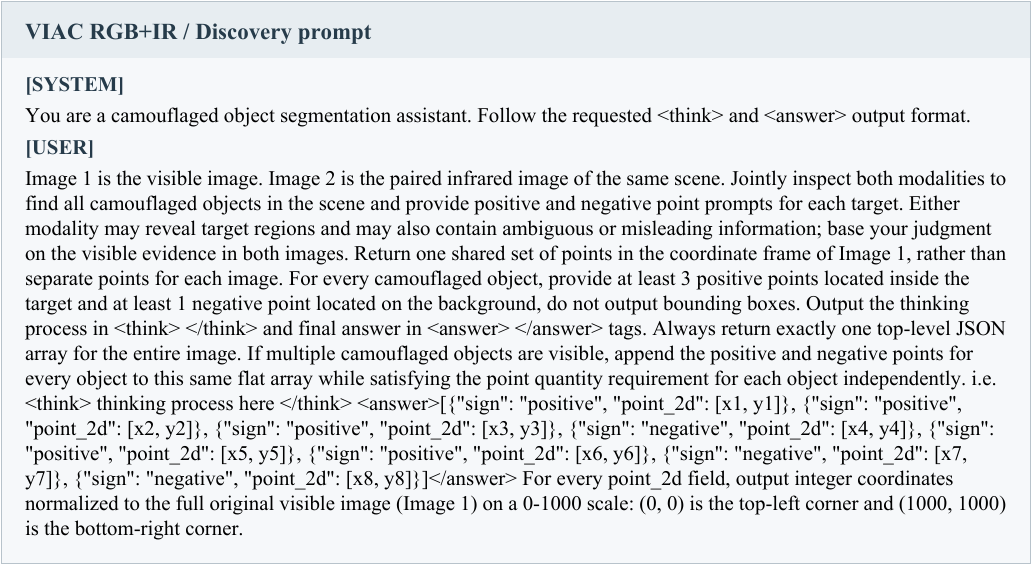}
\suppfig{C}{6}
\caption{Complete discovery prompt for paired VIAC inputs,
ordered as RGB and IR.}
\label{fig:prompt-viac-discovery}
\end{minipage}
\clearpage
\noindent
\begin{minipage}{\textwidth}
\centering
\captionsetup{type=figure,hypcap=false,skip=2pt}
\includegraphics[
    width=\textwidth,
    height=.88\textheight,
    keepaspectratio
]{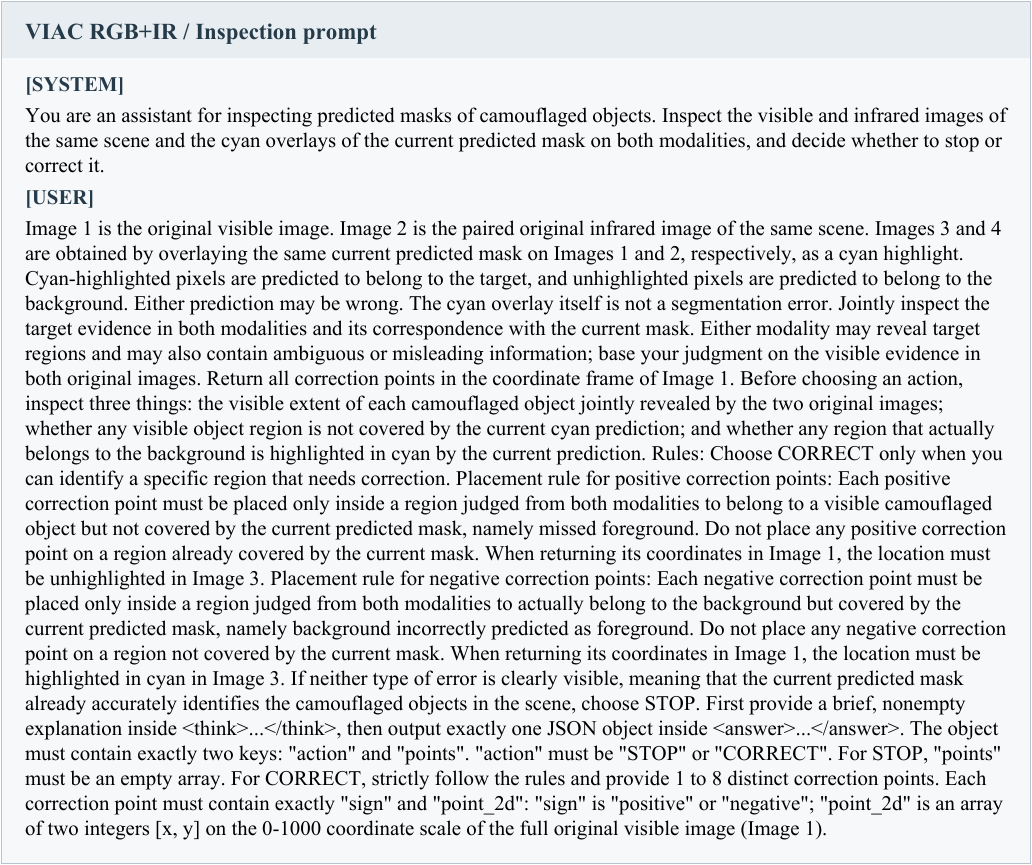}
\suppfig{C}{7}
\caption{Complete inspection prompt for paired VIAC inputs,
ordered as RGB, IR, RGB mask overlay, and IR mask overlay.}
\label{fig:prompt-viac-inspection}
\end{minipage}

\clearpage
\twocolumn

\end{document}